%% file: main.tex
\ifdefined\XeTeXversion
\else
  \pdfoutput=1
\fi
\PassOptionsToPackage{table}{xcolor}
\documentclass[10pt,logo,onecolumn,copyright]{nv}

\usepackage{graphicx}
\usepackage{xcolor}
\usepackage[utf8]{inputenc}
\usepackage[T1]{fontenc}
\usepackage{times}
\usepackage{amsmath}
\usepackage{amssymb}
\usepackage{mathtools}
\usepackage{booktabs}
\usepackage{multirow}
\usepackage{tabularx}
\usepackage{float}
\usepackage{url}
\usepackage[square,sort,comma,numbers]{natbib}
\usepackage{xspace}
\usepackage{pifont}
\usepackage{etoolbox}
\usepackage{listings}
\usepackage[capitalize]{cleveref}

\definecolor{nvidiagreen}{HTML}{76B900}
\hypersetup{
  colorlinks=true,
  citecolor=nvidiagreen,
  linkcolor=nvidiagreen,
  urlcolor=nvidiagreen
}
\renewcommand{\today}{2026-12-03}

\lstdefinestyle{paperprompt}{basicstyle=\fontsize{7}{8.4}\selectfont\ttfamily,
  columns=fullflexible,breaklines=true,breakatwhitespace=true,
  keepspaces=true,showstringspaces=false,frame=single,framesep=5pt,
  xleftmargin=6pt,xrightmargin=6pt,aboveskip=8pt,belowskip=8pt}

\newcommand{\cmark}{\ding{51}}
\newcommand{\xmark}{\ding{55}}
\newcommand{\ours}{USDCraft~v2\xspace}
\newcommand{\bench}{DailyAct\xspace}
\newcommand{\vone}{USDCraft\xspace}
\newcommand{\vonecite}{USDCraft~\cite{usdcraft_v1}\xspace}
\newcommand{\mini}{Mini Workflow\xspace}
\newcommand{\best}[1]{\textbf{#1}}
\newcommand{\narrowfloat}{0.62}

\title{USDCraft v2: Self-Improving Physics-Typed Programmatic Modeling of Everyday Objects for Simulation}

\author{
\parbox{\linewidth}{
\centering
\vspace{-5pt}
{\fontsize{9pt}{16pt}\selectfont\textbf{Chuanrui Zhang\textsuperscript{1\thinspace2\thinspace*}, ~ Duomin Wang\textsuperscript{1\thinspace\textdagger}, ~ Zaijia Yang\textsuperscript{2}, ~ Lu Shi\textsuperscript{1}, ~ Daquan Zhou\textsuperscript{3}, ~ Ruihua Zhang\textsuperscript{1}, ~ Ziwei Wang\textsuperscript{2}}}
\\
\vspace{2.2mm}
{\fontsize{8.7pt}{11pt}\selectfont \textsuperscript{1}NVIDIA \quad \textsuperscript{2}NTU \quad \textsuperscript{3}PKU}
\\
\vspace{0.2em}
{\fontsize{8.2pt}{10pt}\selectfont \textsuperscript{*} This work was conducted during an internship at NVIDIA. \quad \textsuperscript{\textdagger} Project Leader.}
\\
\vspace{5pt}
{\fontsize{9pt}{11pt}\selectfont
\href{https://nvlabs.github.io/USDCraft/v2/}{\raisebox{-0.15em}{\includegraphics[height=1em]{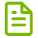}}\hspace{0.35em}\textbf{Project Page}}\hspace{1.5em}\href{https://github.com/NVlabs/USDCraft}{\raisebox{-0.15em}{\includegraphics[height=1em]{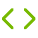}}\hspace{0.35em}\textbf{Code}}\hspace{1.5em}\href{https://huggingface.co/datasets/nvidia/USDCraft-Daily-10K}{\raisebox{-0.15em}{\includegraphics[height=1em]{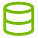}}\hspace{0.35em}\textbf{Dataset}}}
\\
\vspace{2pt}
}
}

\begin{abstract}
\input{sec/0_abstract_body}
\end{abstract}

\begin{document}
\maketitle

\vspace{6pt}
\input{fig/teaser}

\input{sec/1_intro}
\input{sec/2_related}

\input{sec/3_method}
\input{sec/4_experiments}
\input{sec/5_conclusion}

{
  \small
  \bibliographystyle{unsrtnat}
  \bibliography{references}
}

\clearpage
\input{supp/0_guide}

\clearpage
\appendix
\raggedbottom
\input{supp/1_implementation}

\input{supp/2_dailyact}
\input{supp/3_experiments}
\input{supp/5_selfimprove}
\input{supp/7_qualitative}
\input{supp/9_prompts}

\end{document}

%% file: sec/0_abstract_body.tex
Simulation-ready everyday objects are essential for robot learning in simulation, where policies must handle objects that combine physically different parts.
Existing generators cannot give every part of an object its own physical model.
Even with the right physical models, an asset often fails to simulate stably, and prior methods repair it by simulating each object separately, so a fix found for one object does not help the next.
To address these limitations, we introduce USDCraft v2, which formulates everyday-object generation as self-improving physics-typed programmatic modeling with a coding agent.
We build a self-improving loop that keeps every fix for a simulation failure in the harness system, where it improves the generation of all later objects.
The loop improves three modules of this system, namely stability rules that set the solver parameters of each part from its material and geometry, simulation-free validation that statically checks the physical validity of each edit, and in-simulation validation, which the loop runs on development assets under a library of everyday actions.
To represent everyday objects, the agent writes an executable part program in which every part is typed as a rigid body, rod, shell or volume, and the parts are joined by couplings.
We further build DailyAct, a benchmark that tests the stability and function of generated assets under everyday actions.
Experiments show that USDCraft v2 generates more stable and functional objects than prior generators, and that policies trained in simulation on our generated deformable objects transfer successfully to a real robot.
We also test the self-improving loop on deformable objects and liquids, and show that the improvements the agent makes by itself carry over to objects it has not seen.

%% file: fig/teaser.tex
\begin{center}
  \centering
  \captionsetup{type=figure}
  \setlength{\abovecaptionskip}{10pt}
  \includegraphics[width=\textwidth]{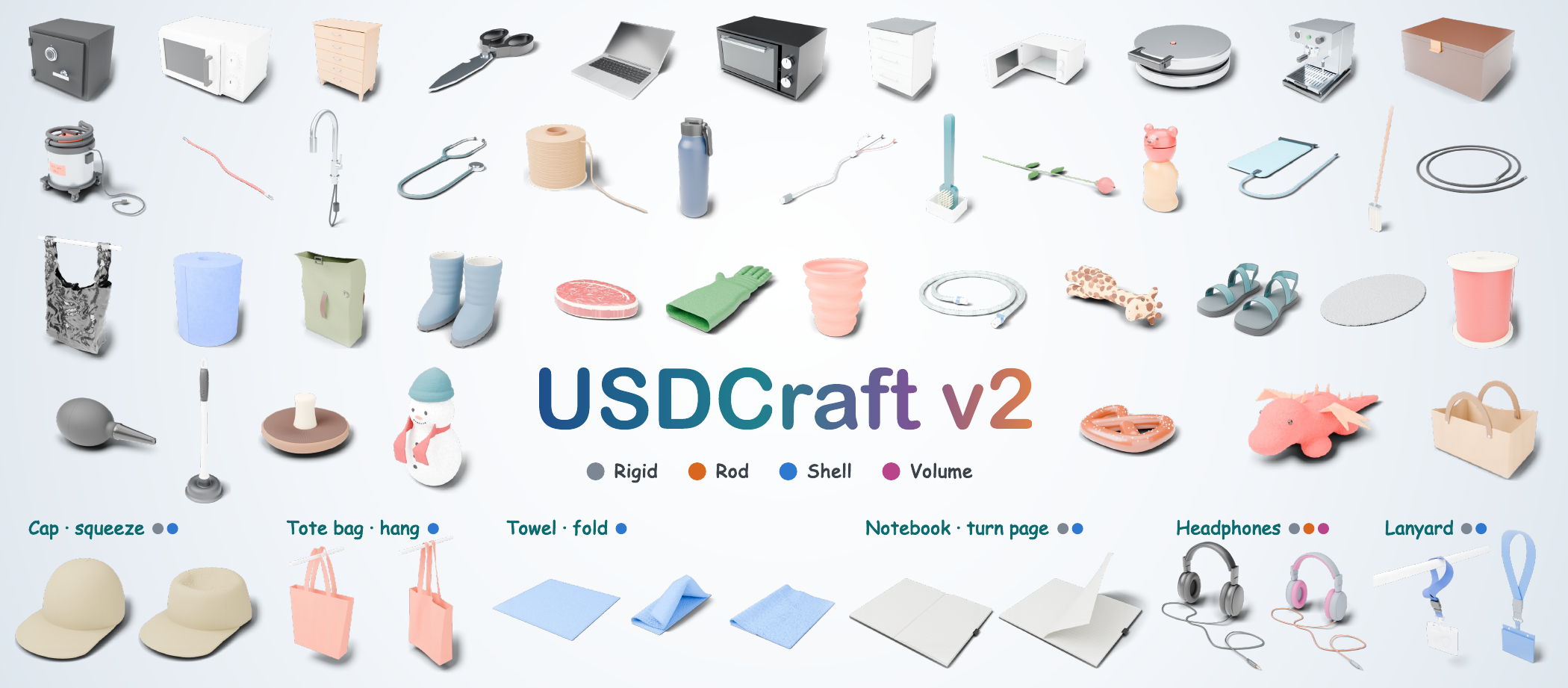}
  \captionof{figure}{\textbf{Simulation-ready everyday objects generated by \ours.} Top: assets generated by \ours. Bottom: assets that combine different part types, marked by the colored dots, and their simulation results in Isaac Sim under different everyday actions.}
    \label{fig:teaser}
    \vspace{-4pt}
\end{center}

%% file: sec/1_intro.tex
\vspace{-10pt}
\section{Introduction}
\label{sec:intro}

\input{tables/tab0_kinds}

Simulation-ready everyday objects are increasingly central to robot learning, where policies are trained and evaluated on simulated interaction before they reach the real world~\cite{behavior1k,robodojo,isaaclab,robocasa}.
However, most everyday objects combine physically different parts: a pair of headphones joins a rigid headband to soft ear cushions and a flexible cable.
Such an object is useful for robot learning only when every part behaves as it does in daily use, the parts stay connected under contact, and the whole asset runs stably in the simulator used for policy training.
Meeting these needs calls for generators that choose a physical model for each part, couple the parts and deliver a simulation-ready asset.

Today, such objects are mostly built by hand for simulation.
Robot-learning benchmarks, real-to-sim data engines and physically annotated asset collections model their deformable objects manually, from scans, or with expert-tuned parameters~\cite{softgym,garmentlab,sim1,physxomni}.
Because this takes much human effort, each work covers only a few object families and a small set of objects, which limits its use for general manipulation.
Policies for everyday use need far more objects than people can model, so robot learning needs generators that build simulation-ready objects from text, images or meshes.
Asset generators first targeted rigid and articulated objects, generating separate parts and connecting them by joints~\cite{articraft,physxanything,zhang2026simart,usdcraft_v1}.
Recent work extends generation to deformable objects, either by treating the whole object as one deformable body~\cite{diaggen,deformsmith} or by attaching approximate compliance models to rigid mechanisms~\cite{physag3d}.
None of these generators covers all part types and their combinations (\cref{tab:kinds}), so objects such as the headphones above, which combine rigid, volume and rod parts, remain out of reach.
Combining part types is difficult because each part type needs its own representation and solver settings, and the couplings between them must keep the whole asset stable in one simulator.
Deformable generators also reach a stable asset only by simulating and repairing that asset repeatedly~\cite{diaggen,physag3d,deformsmith}, which is slow and costly.
A fix found for one object is not carried over to the next.

To address these limitations, we introduce \textbf{\ours}, which formulates everyday-object generation as self-improving physics-typed programmatic modeling.
\ours builds a self-improving loop in which the agent runs everyday actions in simulation, diagnoses the failures and writes each fix into the harness system rather than into the asset, where it improves the generation of all later objects.
The loop starts from in-simulation validation, which runs a library of everyday actions on development assets in Isaac Sim~\cite{isaacsim}, and the failures it finds drive the improvement of two further modules.
Stability rules derive stable solver settings from the physical quantities of each part, and simulation-free validation detects many physically invalid assets offline before they are simulated.
After the improvement, generation needs no simulation, which keeps it fast and low-cost.
To represent everyday objects, \ours assigns each part a rigid body, rod, shell or volume according to how it behaves in daily use, and couples the parts with connections that stay stable in one simulator (\cref{fig:program}).
We also support text-, image- and mesh-conditioned generation of simulation-ready objects with mixed physical types (\cref{fig:teaser}).

We evaluate \ours on \bench, a benchmark of 60 objects with diverse combinations of part types under everyday actions such as pressing, folding, hanging and squeezing.
On objects with deformable parts, \ours succeeds on 90.0\% of the action runs, against at most 50.1\% for prior generators.
We test self-improvement in two controlled experiments, in which the agent alone raises the action success on unseen test objects from 64.4\% to 76.4\% and extends the harness to liquids.
Policies trained only on our generated assets transfer to a real robot with 65\% to 85\% success.
We will release the code, the self-improving system and the dataset generated by \ours.

Our key contributions are as follows:
\begin{itemize}
    \item We build a harness self-improvement loop that writes the fixes for simulation failures into the harness system shared by all objects.
    \item We introduce stability rules and simulation-free validation, which carry the improvements of the loop and enable stable generation without simulation.
    \item We show that \ours yields the most stable deformable objects, improves on unseen objects by itself, and trains policies that transfer to a real robot.
\end{itemize}

%% file: tables/tab0_kinds.tex
\definecolor{markgreen}{rgb}{0.13,0.59,0.25}
\definecolor{markred}{rgb}{0.84,0.15,0.16}
\newcommand{\ymark}{\textcolor{markgreen}{\ding{51}}}
\newcommand{\nmark}{\textcolor{markred}{\ding{55}}}
\definecolor{markyellow}{rgb}{0.93,0.66,0.08}
\newcommand{\pmark}{\textcolor{markyellow}{\ding{51}}}
\begin{table}[t]
  \centering\begin{minipage}{\narrowfloat\linewidth}
  \centering
  \caption{\textbf{Physical representations supported by each method.} Rigid includes articulation, and Mixed combines representations in one object. \ymark: supported; \pmark: partial support; \nmark: not supported.}
  \label{tab:kinds}
  \small
  \setlength{\tabcolsep}{0pt}
  \begin{tabular*}{\linewidth}{@{\extracolsep{\fill}}l ccccc c@{}}
    \toprule
    & \multicolumn{5}{c}{Physical representation} & \\
    \cmidrule(lr){2-6}
    Method & \footnotesize Rigid & \footnotesize Rod & \footnotesize Shell & \footnotesize Volume & \footnotesize Fluid & \footnotesize Mixed \\
    \midrule
    Articraft~\cite{articraft}               & \ymark & \nmark & \nmark & \nmark & \nmark & \nmark \\
    PhysX-Anything~\cite{physxanything}      & \ymark & \nmark & \nmark & \nmark & \nmark & \nmark \\
    \vonecite                                & \ymark & \nmark & \nmark & \nmark & \nmark & \nmark \\
    DiagGen~\cite{diaggen}                   & \nmark & \nmark & \nmark & \ymark & \nmark & \nmark \\
    DeformSmith~\cite{deformsmith}           & \nmark & \nmark & \nmark & \ymark & \nmark & \nmark \\
    PhysAg3D~\cite{physag3d}                 & \ymark & \ymark & \ymark & \pmark & \nmark & \pmark \\
    \midrule
    \textbf{\ours}                           & \ymark & \ymark & \ymark & \ymark & \ymark & \ymark \\
    \bottomrule
  \end{tabular*}
  \vspace{-8pt}
\end{minipage}
\end{table}

%% file: sec/2_related.tex
\section{Related Work}
\label{sec:related}

\input{fig/fig_program_teddy}

\paragraph{Model-based asset generation.}
Learned models recover articulated objects from images or meshes, either by assembling parts from asset libraries~\cite{urdformer} or by predicting part segmentation, joints and physical attributes~\cite{physx3d,physxanything,zhang2026simart,li2025particulate,wang2026artllm}.
They learn from datasets of rigid articulated objects, so they output rigid parts connected by joints, and PhysX-Omni~\cite{physxomni} annotates each part with elastic constants but still exports rigid links.
No comparable dataset exists for simulation-ready objects with deformable parts, whose behavior also depends on solver settings that such outputs do not describe.
Other work attaches physics to 3D representations and simulates them in its own solvers~\cite{physgaussian,physdreamer,phystwin,sophy,physgen3d}, yielding dynamic content rather than simulator assets.

\paragraph{Agentic asset generation.}
Agentic methods let a language model plan, build and revise an asset with tools.
One group pairs the agent with a 3D generative model that supplies the geometry.
DiagGen~\cite{diaggen} generates part meshes with OmniPart~\cite{yang2025omnipart}, merges them into one tetrahedral body with per-part materials and repairs it with simulation-based diagnostics, and DeformSmith~\cite{deformsmith} turns a generated mesh into a homogeneous neo-Hookean volume refined through simulated probes.
PhysAg3D~\cite{physag3d} generates a whole-object mesh with TRELLIS.2~\cite{xiang2025trellis2} and attaches joints and approximate compliance models to it, and CoDimRecon~\cite{codimrecon} reconstructs scenes from multi-view images, generates a reference mesh of each object with SAM~3D~\cite{sam3d2025} and gives each object one curve, surface or volume model.
Their assets are bounded by the generated mesh, which is not separated by physical type, and they give an object either a single deformable model or approximate compliance.
Another group lets the agent author the whole asset as an executable program.
Articulate-Anything~\cite{articulateanything} assembles retrieved meshes with generated code refined by a critic, and Articraft~\cite{articraft} writes URDF through an SDK that returns execution and validation feedback.
Procedura~\cite{procedura} places parts with typed mates and a visual critic, and \vonecite grounds the program in a measured source mesh.
These methods are not bounded by a generator, but they build only rigid parts and joints.
In both groups, feedback revises only the object at hand, whereas \ours uses it to improve the harness system shared by all objects.

\vspace{-2pt}
\paragraph{Deformable objects for robot learning.}
Simulated deformable objects support robot learning on cloth, rope and garment manipulation, from reinforcement-learning benchmarks~\cite{softgym} and garment simulators~\cite{garmentlab} to physics-aligned simulators that scale demonstration data in deformable worlds~\cite{sim1}.
These objects are modeled by hand for a few families, whereas everyday objects often combine rigid, rod, shell and volume parts, each needing its own physical model and a coupling in one simulator.
Whether a deformable asset simulates stably also depends on discretization and solver variables that a valid program leaves open.

%% file: fig/fig_program_teddy.tex
\begin{figure*}[t]
  \centering
  \includegraphics[width=\linewidth]{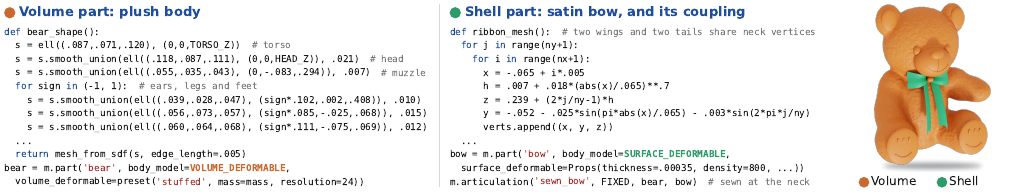}
  \caption{\textbf{A physics-typed part program.} The agent writes the geometry and physical type of each part and how the parts are coupled.}
  \label{fig:program}
  \vspace{-12pt}
\end{figure*}

%% file: sec/3_method.tex
\section{Method}
\label{sec:method}

\input{fig/fig2}

\ours generates each asset with a coding agent in our harness system, and improves this system with a self-improving loop, as shown in \cref{fig:pipeline}.
Generation follows the agentic workflow of \vonecite, in which a coding agent writes an executable asset program with feedback from the SDK and compiles it into an OpenUSD asset.
We describe the part program that represents everyday objects in \cref{sec:method-typing}, the loop in \cref{sec:method-hsi}, and the three modules of the harness that the loop improves in \cref{sec:method-rules,sec:method-validation,sec:method-insim}.

\subsection{Physics-typed part programs}
\label{sec:method-typing}

To represent everyday objects, the part program gives every part a physical type and every connected pair a coupling.

\vspace{-2pt}
\paragraph{Part typing.}
The asset program of \vone builds only rigid parts and joints, but parts of an everyday object differ in the dimension in which they store elastic energy, not only in their material.
A cable bends and twists along a curve, cloth stretches and bends as a surface, and a cushion deforms in volume, and no choice of Young's modulus $E$ turns one of these models into another.
We therefore type each part in the program as a rigid body, a 1D rod, a 2D shell or a 3D volume, and couplings join parts of different types.
The agent chooses the type by how the part behaves in daily use rather than by its material, so a PET bottle that keeps its shape is rigid while a squeeze bottle is a shell.
The compiler acts on the type, which fixes how the part is discretized and which construction realizes each of its couplings.
For each type, the SDK documentation explains its meaning, when to use it and its material priors, such as the bending stiffness $EI = E\pi r^{4}/4$ of a solid rod of radius $r$.

\vspace{-2pt}
\paragraph{Part coupling.}
Typing each part is necessary but not sufficient, because a PhysX~\cite{isaacsim} articulation requires its joints to form a tree, and a deformable body connects to another body only by pinning its nodes inside the partner's geometry.
These defaults fail for common couplings.
Two cloth panels cannot be attached at all, a thin fitting in a soft body pins too few nodes to hold it, a margin between two volumes tears them apart when the simulation starts, a cord looping back to its clasp breaks the tree, and a segmented rod meets its fitting at half a segment and is too soft there.

We therefore treat a coupling as a relation between two typed parts and let the compiler realize it with a construction that is valid for that pair of types.
Cloth panels joined by sewing are welded along their seams into a single connected surface, so the seam is carried by shared nodes rather than by an attachment.
A shell or volume attached to a rigid part is pinned at all nodes within a 4\,mm margin of the partner and its contacts with the partner are filtered, while two volumes are pinned only where their meshes overlap.
A rod leaves a rigid fitting through an end joint with bending stiffness $2EI/l$, and a rod that returns to its fitting is closed by a joint kept outside the articulation tree.
Each of these couplings thus takes a form that the engine can simulate, and the agent states only which parts are joined and how, without writing engine attachments, as in \cref{fig:program}.

\subsection{Harness self-improvement}
\label{sec:method-hsi}

\input{tables/tab_hsi_tools}

Rules and checks written in advance cannot anticipate every failure of deformable assets, and repairing a failing asset in simulation removes the failure for that object only.
We therefore build a loop in which the agent improves the harness system from simulation failures on a set of development objects.
The loop consists of tools that the agent calls, listed in \cref{tab:hsi-tools}, which generate and compile assets with the current harness, run their everyday actions in Isaac Sim, and return the failed checks and the video of each run.
Humans act only before the loop starts, when they specify the development objects with their everyday actions and expected responses, and the budget with a stopping rule.
Afterwards the agent works alone, and it may edit the three modules of the harness but never a generated asset.

In round $k$, the agent generates the development objects with the current harness $H_k$, runs their actions in simulation, and collects the runs whose response differs from the expected one as $\mathcal{F}_k$.
For each failure, it inspects the video and the failed checks, diagnoses the cause and edits the module that can remove it.
A failure that a solver variable can remove becomes a stability rule, one that needs a change of the object becomes a validation check or guidance returned to the generating agent, and an action that was executed or measured wrongly is corrected by an update to in-simulation validation.
The agent then reruns the failing objects with a regression subset, and keeps the update only if the failures are removed, no passing object regresses and the unit tests of the harness pass.
The kept updates are committed with the failures they came from and yield $H_{k+1}$.

\subsection{Stability rules}
\label{sec:method-rules}

A correctly typed and coupled asset can still diverge or collapse, because its stability also depends on solver and discretization variables such as joint armature, segment length and solver iterations.
Engine defaults are tuned for rigid bodies, and the agent has no physical basis for choosing them.
A stability rule expresses stability by a dimensionless number of the discretized model and derives the solver variables from it at compile time.
A rod with bending stiffness $EI$ is compiled into a chain of capsules of length $l$ joined by springs of stiffness $k = EI/l$.
Its segments are light but stiff, so without armature the joint mode is too fast for the time step $\Delta t$, and the rod then depends on the solver iterations or diverges.
Since link inertia only lowers the mode frequency, a joint with armature $a$ is stable if
\begin{equation}
  \Pi_{\omega} = \Delta t\,\sqrt{k/a} \;\le\; \tfrac{1}{2}
  \quad\Longleftrightarrow\quad
  a \;\ge\; 4k\,\Delta t^{2},
  \label{eq:rod}
\end{equation}
where the bound $\tfrac12$ is calibrated in simulation, and the compiler sets $a = 4k\Delta t^{2}$ and $l$ to half the rod's gravity bending length $(EI/\lambda g)^{1/3}$ with mass per length $\lambda$.
A shell faces a different problem, because with the default solver iterations a self-supporting wall such as that of a squeeze bottle behaves several times softer than its material.
For a shell of thickness $t$, areal density $\rho_A$, Poisson's ratio $\nu$ and largest extent $L$, the bending length
\begin{equation}
  L_b = \left(\frac{D}{\rho_A g}\right)^{1/3}, \qquad D = \frac{E t^{3}}{12(1-\nu^{2})}
  \label{eq:shell}
\end{equation}
separates such self-supporting shells from draping cloth, and the compiler assigns 128 instead of 16 iterations when $\Pi_b = L_b/L \ge 0.3$, a threshold calibrated in simulation.
Each number mixes solver and physical variables, and the variable that can bring it into range decides how it is enforced.
When a solver variable can do so, as the armature in \cref{eq:rod} does, the compiler sets it without changing the object.
When only a physical quantity or the geometry can do so, the number becomes a validation check returned to the agent.
The generating agent therefore decides only the physical quantities and the geometry of an object, and the compiler decides the solver variables.

\subsection{Simulation-free validation}
\label{sec:method-validation}

Some instabilities can only be removed by changing the object, for example a cloth authored standing far taller than it can support or an object whose center of mass lies outside its support.
Simulation-free validation evaluates these conditions statically on the compiled model.
Each check $c$ compares a number $\Pi_c$ of the part program $P$ with an admissible range $I_c$, and validation returns the diagnostics
\begin{equation}
  \mathcal{V} = \big\{\, (c, \Pi_c) \;\big|\; \Pi_c(P) \notin I_c \,\big\},
  \label{eq:validation}
\end{equation}
each with a message that names the part and the physical quantity to change.
For example, a cloth standing to height $H_c$ with nothing holding it is flagged when $\Pi_c = H_c/L_b$ exceeds 10, since it then folds into a heap when the simulation starts.
A check is either an error, which blocks completion, or a warning, which the agent judges itself.
Validation runs in the same tool call as the edit that requests it, so the agent revises $P$ from $\mathcal{V}$ until no error remains.
We rely on these offline checks and run no simulation during generation, which makes generation faster and cheaper.

\subsection{In-simulation validation}
\label{sec:method-insim}

The two modules above act in every generation, whereas in-simulation validation runs only in the self-improving loop and in evaluation, where it tests a finished asset as it is used.
It holds a library of everyday actions, such as picking up, squeezing, hanging, folding, pulling and opening, and each object lists the actions that apply to it with the expected response of each, such as a squeezed sponge that gives way and recovers.
To execute an action, the asset first settles on a table, and a scripted grip then holds the named part and moves it along the path of the action while the motion of every part is recorded.
The test program judges a run from the recorded motion by two criteria.
A run is stable if the asset loads, comes to rest and neither diverges, collapses nor comes apart during the action, and the action succeeds if the recorded response matches the expected one in direction and magnitude.
These criteria define the failures $\mathcal{F}_k$ that drive the loop.
The loop also improves this module, since a wrongly executed or measured action hides how an asset really behaves.
The expected responses and the two criteria are defined by humans from how the real object behaves, and the agent cannot change them.
It may only fix the test program, for example a press that is applied in the wrong way or an asset parameter that fails to take effect.

%% file: fig/fig2.tex
\begin{figure*}[t]
  \centering
  \includegraphics[width=\linewidth]{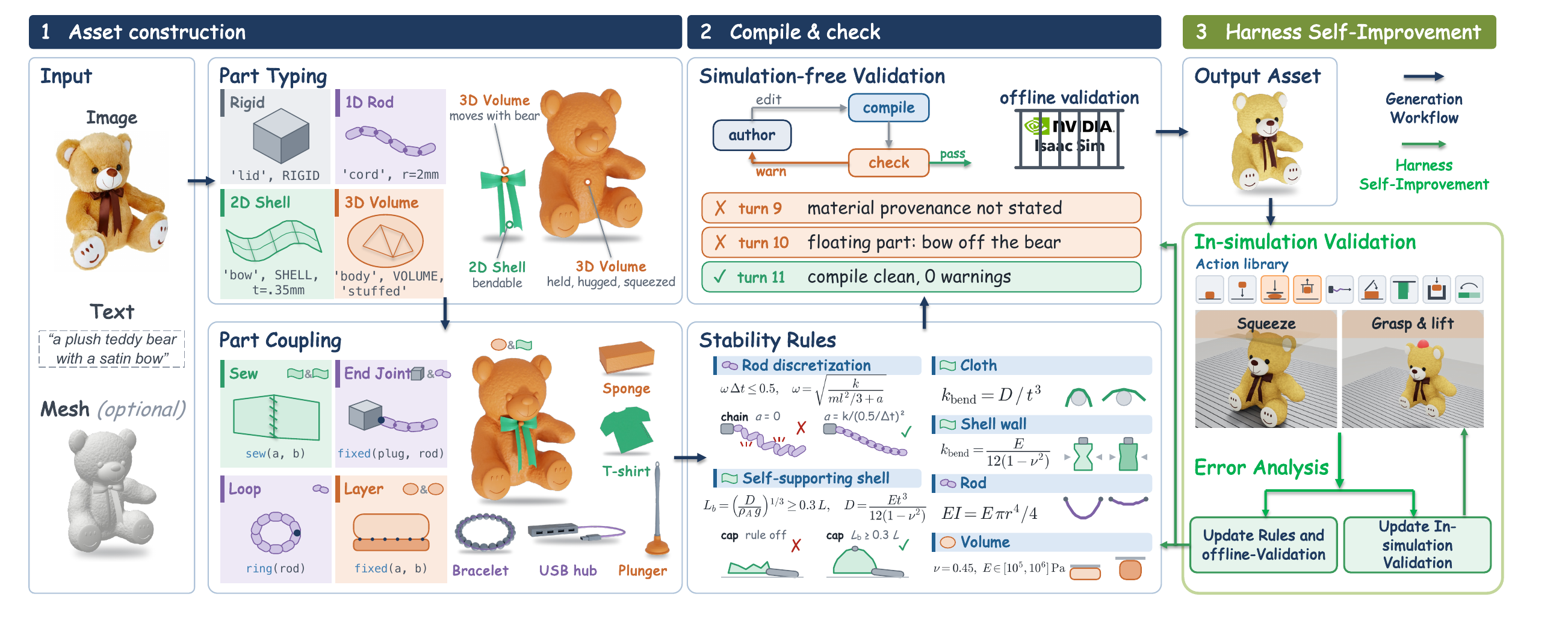}
  \vspace{-24pt}
  \caption{\textbf{Overview of \mbox{\ours\unskip}.} A coding agent writes a physics-typed part program, which the harness system compiles with stability rules and checks with simulation-free validation, without launching a simulator. The self-improving loop runs development assets in simulation and writes the fix for each failure back into the harness. Blue: generation; green: self-improvement.}
  \label{fig:pipeline}
  \vspace{-8pt}
\end{figure*}

%% file: tables/tab_hsi_tools.tex
\begin{table}[t]
  \centering\begin{minipage}{\narrowfloat\linewidth}
  \centering
  \caption{\textbf{Tools of the self-improving loop.} \textsc{Act} is the only tool that runs a simulation.}
  \label{tab:hsi-tools}
  \footnotesize
  \setlength{\tabcolsep}{4pt}
  \begin{tabular}{@{}lp{0.74\linewidth}@{}}
    \toprule
    Tool & What it does \\
    \midrule
    \textsc{Generate} & Generates the development objects with the current harness. \\
    \textsc{Compile} & Recompiles an existing part program with the edited harness. \\
    \textsc{Act} & Runs everyday actions on an asset in Isaac Sim and records the trajectory. \\
    \textsc{Render} & Renders the video of a run or views of an asset. \\
    \textsc{Judge} & Compares a run with the expected response and lists the failed checks. \\
    \textsc{Test} & Runs the unit tests of the harness. \\
    \textsc{Commit} & Stores an update in the harness and records the failure it came from. \\
    \bottomrule
  \end{tabular}
  \vspace{-8pt}
\end{minipage}
\end{table}

%% file: sec/4_experiments.tex
\vspace{-2pt}
\section{Experiments}
\label{sec:exp}
\input{tables/tab1_main}
\input{fig/fig3_comparison}
\input{tables/tab3_lightwheel}

We compare \ours with prior generators on everyday objects with rigid and deformable parts and on articulated objects.
We then run the self-improving loop in a controlled setting, ablate the components of \ours, and deploy policies trained on its assets on a real robot.
More details are given in the appendix.

\vspace{-2pt}
\subsection{Evaluation setup}
\label{sec:bench}

\vspace{-2pt}
\paragraph{Benchmark.}
We build \bench to test whether an asset stays stable and responds as its real counterpart does under the everyday actions people apply to an object.
It contains 60 everyday objects given as photographs, of which 8 are rigid articulated objects and 52 contain deformable parts.
Every method receives the same photograph of an object as its only input.
Each object is annotated with the physical type of each part and with its everyday actions and expected responses, and the full list is given in \cref{sec:supp-dailyact}.
We evaluate in Isaac Sim with PhysX, a simulator commonly used to train robot policies.
Every action runs three times at a time step of $\Delta t = 1/120$\,s, once as authored and twice with the object turned by $\pm15^{\circ}$ and the grasp shifted by up to 1\,cm.
This gives 130 actions and 390 action runs, 51 on rigid and 339 on deformable objects.
We also evaluate on the articulated objects of Lightwheel~\cite{lightwheel_simready_2025}.

\paragraph{Metrics.}
Stable is the share of objects whose asset loads, comes to rest and survives every action without diverging, collapsing or falling apart.
Action success rate (Action SR) is the share of action runs whose response matches the expected one in direction and magnitude, and component accuracy (Comp.\ Acc.) is the share of parts given the annotated physical type.
A vision-language judge, Claude Opus 5.5~\cite{anthropic2026claudeopus55}, rates fidelity to the input photo (Condition) and the physical plausibility of the action videos (Physics) from 1 to 5 on anonymized results, averaged over three runs.
We also report the generation time and cost per object.
An object for which a method produces no asset scores zero, and 1 for the judge.
On Lightwheel we follow the metrics of \vone, namely part F1, static and articulated gIoU, and the angle and location errors of joint axes.

\vspace{-4pt}
\paragraph{Baselines.}
We compare with the articulated-object generators Articraft~\cite{articraft} and \vone, and with \mini, a coding agent that writes PhysX assets directly with general tools.
We also compare with two generators of deformable objects that build on 3D generative models.
DiagGen~\cite{diaggen} segments the photo, generates a mesh for each part with OmniPart~\cite{yang2025omnipart}, infers the material of each part with a vision-language model and simulates the object as one tetrahedral body.
PhysAg3D~\cite{physag3d} generates a textured mesh of the whole object with TRELLIS.2~\cite{xiang2025trellis2}, and an agent then attaches joints, deformable regions and compliance models to this mesh and refines them from rendered interactions.
The external baselines run their official code with default settings, and every method uses GPT-6 Astra~\cite{openai2026astra} with low reasoning effort as its language model.
Articraft, \vone and \mini output OpenUSD and are loaded as is, and the assets of DiagGen and PhysAg3D are converted to OpenUSD with their own geometry, scale, mass and material parameters, as detailed in \cref{sec:supp-conversion}.
The parts of every asset are matched by hand to the annotated ones, so every method receives the same actions in the same scene.
On Lightwheel we also list the learned methods PhysX-Anything~\cite{physxanything}, Articulate AnyMesh~\cite{qiu2025anymesh}, Particulate~\cite{li2025particulate} and Instruct-Particulate~\cite{li2026instructparticulate}, together with USDCraft.

\subsection{Implementation details}
\label{sec:exp-impl}

\ours runs GPT-6 Astra with low reasoning effort for at most 64 turns and 1,920\,s per object, and all simulations use Isaac Sim 6.0.1 with PhysX on NVIDIA L40S GPUs.
Each object is generated once, and all results of \ours outside the self-improvement experiment use the same fixed harness, which was built by earlier runs of the self-improving loop without access to the \bench objects.
Each asset is stored with its program, and the compiler rebuilds it from the program alone in a clean workspace, so every reported asset can be reproduced without calling the language model.
To reduce agent turns, we adopt the action fusion of SoL-Pi~\cite{liu2026solpi}, in which an edit of the program runs validation in the same tool call.
From text descriptions and images, we further use \ours to generate USDCraft-Daily-10K, a dataset of everyday objects with diverse part combinations that we will release.

\subsection{Main results}
\label{sec:exp-main}

\Cref{tab:main} reports the results on \bench, and we show the qualitative comparison in \cref{fig:comparison}.
On objects with deformable parts, \ours succeeds on 90.0\% of the action runs and keeps 98.1\% of the objects stable, against 50.1\% and 76.9\% for the best prior generator, PhysAg3D.
Articraft and \vone support only rigid parts, so their deformable parts cannot give way.
DiagGen and PhysAg3D give an object one deformable body or approximate compliance, so parts of different types do not respond separately.
Both are also bounded by the mesh of their 3D generator, fail where this mesh is poor, and need many refinement rounds, taking 19.0 and 40.0\,min per object against 7.6\,min for \ours.
\mini chooses the physical type of each part as accurately as ours, yet only 7.7\% of its deformable objects stay stable.
On rigid articulated objects, \ours succeeds on every action run.

\subsection{Comparison on articulated objects}
\label{sec:exp-bench}

\Cref{tab:lightwheel} compares \ours with articulated-object methods on Lightwheel, a set of 243 human-modeled articulated objects.
All methods except Articraft and PhysX-Anything leverage mesh as input.
\ours and \vone receive the same object-function guidance, and the numbers of the other rows are those reported by \vone.
\ours is comparable to \vone in part F1, gIoU and joint-axis errors.
Its gain comes mainly from small functional parts, as it recovers 89\% of the ground-truth buttons against 78\% for \vone.

\subsection{Harness self-improvement}
\label{sec:exp-hsi}

\input{fig/fig_hsi}
\input{tables/tab5_hsi}

We run the self-improving loop once in a controlled setting, starting from a clean baseline harness that has physics-typed part programs but no stability rules and no physical checks.
The agent, Claude Opus 5.5, improves it for four rounds on 24 development objects, with no access to the 60 test objects of \bench.
Of the test objects, 49 belong to object types absent from the development set.
After the loop, we generate the test objects twice with the initial and twice with the final harness.
The loop also updates in-simulation validation, so results use its final version unless noted.

\Cref{tab:hsi} and \cref{fig:hsi} compare the harness before and after the loop.
With the initial harness, cords diverge within the first second, thin shells lose their drawn shape, and flat textiles are built in the pose of their photograph and cannot be folded.
The agent keeps 20 of its 24 proposed updates, among them a rod rule for cords, a rest-shape rule for shells and guidance to build flat textiles flat.
On the development set, action success rises from 77.0\% to 95.9\% and every object becomes stable.
These fixes carry over to the unseen test objects, where action success rises from 64.4\% to 76.4\%.
The gain concentrates on the 19 test objects with a cord, where it rises from 45.6\% to 76.2\%.
On the 49 test objects of a new type, it still rises from 65.2\% to 77.4\%.
Removing the updates of any one module lowers action success (\cref{tab:hsi}, bottom), where the last row scores the same assets with the initial in-simulation validation.
The stability rules matter most, and the updates to simulation-free validation show mainly on the development set and the cord subset.
The loop thus improves all three modules.
The fixed harness behind our main results accumulates many such loops, so it scores higher than this single run.

We also run a separate self-improvement experiment on liquids to show support for a kind of physics that the harness did not cover (\cref{fig:hsi}, right).
We use 8 development and 6 held-out text prompts for containers that hold a liquid, each generated twice, and a liquid case passes if the liquid stays in its container at rest and when carried and leaves it when poured.
With the initial harness the liquid is only a visual that cannot pour and no liquid case passes, and after three rounds and \$34 all 16 development cases and 9 of 12 held-out cases pass.
Each loop is paid once, \$147 for deformable objects, whereas DiagGen and PhysAg3D repair each asset separately at \$4.07 and \$9.73 per object.

\subsection{Ablation}
\label{sec:exp-ablation}
\input{tables/tab2_ablation}

\Cref{tab:ablation} adds the components of \ours to \mini one at a time and regenerates the test set after each step.
Physics-typed part programs raise action success from 12.3\% to 64.6\%, stability rules add 17.2 points and simulation-free validation a further 9.5 points.
Component accuracy stays above 92\% in every row, so what fails without typing and coupling is how the engine realizes the physical model, not its choice.
\label{sec:exp-validation}
We also check every test-set asset from its USD alone and compare the prediction with its simulation outcome.
This check detects 123 of the 170 unstable assets across all methods and ablations.

\subsection{Real-to-sim-to-real manipulation}
\label{sec:exp-real}

\input{tables/tab8_real}
\input{fig/fig5_real}

We test whether policies trained only on our assets transfer to real deformable objects in \cref{tab:real}.
We use a UR7e arm and an AgileX PiPER arm on three tasks, folding a towel on both robots, arranging a rope into a square and handing over a USB cable.
For each task, we collect 100 demonstrations in simulation with our asset, train one $\pi_{0.5}$~\cite{black2025pi05} policy per robot on the 200 demonstrations of its two tasks and deploy it on the real robot without real-world data.
The assets of the other methods use the wrong material or do not simulate stably, so they yield no valid demonstrations for these tasks and we report only ours.
Over 20 real trials per setting, the policies succeed in 65\% to 85\% of the trials.
Because the towel, rope and cable are simulated as a shell and rods rather than as rigid bodies, the demonstrations include their deformation as shown in \cref{fig:real}.

%% file: tables/tab1_main.tex
\begin{table*}[t]
  \centering
  \caption{\textbf{Results on the \bench test set.} Action SR is the share of action runs whose response matches the annotated one. Condition and Physics are rated from 1 to 5 by Claude Opus 5.5 on anonymized results. \textbf{Best} and \underline{second best}.}
  \label{tab:main}
  \small
  \setlength{\tabcolsep}{3pt}
  \begin{tabular}{@{}l c c ccccc cc@{}}
    \toprule
    & Deformable & \multicolumn{1}{c}{Rigid \& articulated (8)} & \multicolumn{5}{c}{Deformable (52)} & \multicolumn{2}{c}{Cost per object} \\
    \cmidrule(lr){3-3}\cmidrule(lr){4-8}\cmidrule(l){9-10}
    Method & support & Action SR & Stable & Comp.\ Acc. & Action SR & Condition & Physics & Time (min) & Cost (\$) \\
    \midrule
    Articraft~\cite{articraft} & \textcolor[rgb]{0.84,0.15,0.16}{\xmark} & 58.8 & 73.1 & 23.3 & 34.8 & 3.72 & 1.84 & \underline{6.3} & 1.51 \\
    \vonecite                      & \textcolor[rgb]{0.84,0.15,0.16}{\xmark} & \underline{88.2} & 46.2 & 24.6 & 17.7 & 3.88 & 1.65 & 6.7 & \best{0.71} \\
    DiagGen~\cite{diaggen}     & \textcolor[rgb]{0.13,0.59,0.25}{\cmark} & 23.5 & \underline{76.9} & 50.9 & 37.8 & 2.90 & \underline{2.31} & 19.0 & 4.07 \\
    PhysAg3D~\cite{physag3d}   & \textcolor[rgb]{0.13,0.59,0.25}{\cmark} & 82.4 & \underline{76.9} & \underline{70.3} & \underline{50.1} & 3.44 & 1.99 & 40.0 & 9.73 \\
    \mini                      & \textcolor[rgb]{0.13,0.59,0.25}{\cmark} & 41.2 &  7.7 & \best{95.1} &  8.0 & \underline{4.01} & 1.22 & \best{3.9} & \underline{0.75} \\
    \midrule
    \ours                      & \textcolor[rgb]{0.13,0.59,0.25}{\cmark} & \best{100} & \best{98.1} & \best{95.1} & \best{90.0} & \best{4.11} & \best{3.42} & 7.6 & 0.92 \\
    \bottomrule
  \end{tabular}
\end{table*}

%% file: fig/fig3_comparison.tex
\begin{figure*}[t]
  \centering
  \includegraphics[width=\linewidth]{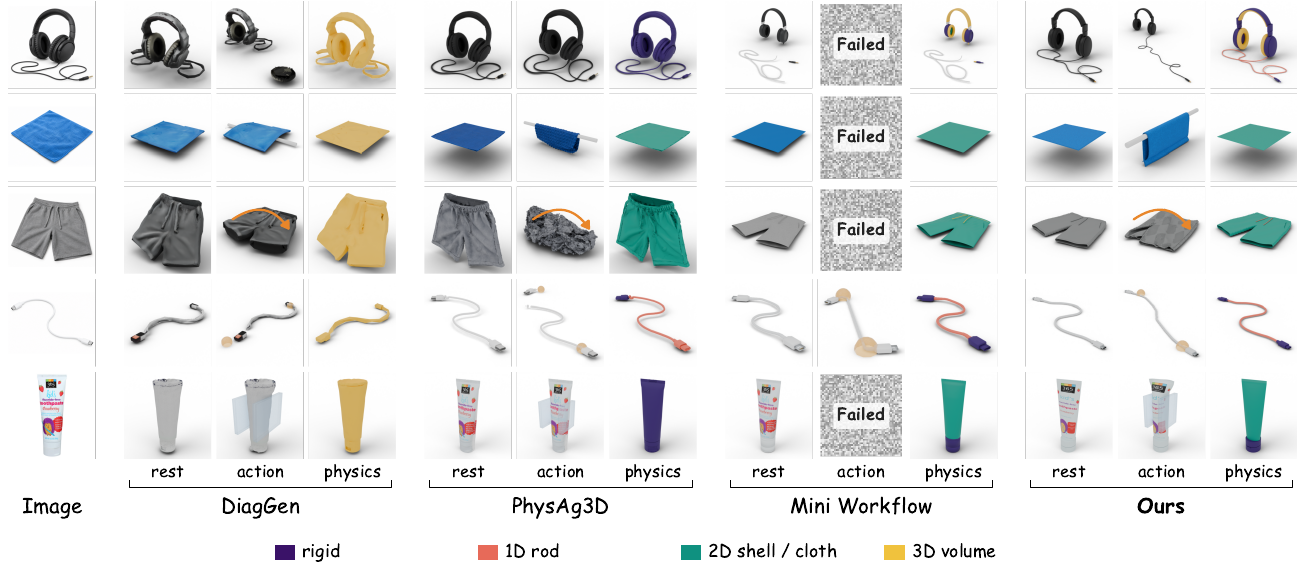}
  \caption{\textbf{Qualitative comparison.} Each method's asset at rest, under the action and with parts colored by the physical model it simulates. Actions from top to bottom: pull the plug, hang on a bar, fold, pull the cable straight and squeeze. Failed: the asset fails to load or diverges.}
  \label{fig:comparison}
  \vspace{-6pt}
\end{figure*}

%% file: tables/tab3_lightwheel.tex
\begin{table}[t]
  \centering\begin{minipage}{\narrowfloat\linewidth}
  \centering
  \caption{\textbf{Comparison on Lightwheel}~\cite{lightwheel_simready_2025}. F1 in \%; AE/LE: joint-axis angle ($^\circ$) and location errors.}
  \label{tab:lightwheel}
  \small
  \setlength{\tabcolsep}{3.5pt}
  \begin{tabular*}{\linewidth}{@{\extracolsep{\fill}}l c c c cc@{}}
    \toprule
    & Part & Static & Artic. & \multicolumn{2}{c}{Joint axes} \\
    \cmidrule(l){5-6}
    Method & F1$\uparrow$ & gIoU$\uparrow$ & gIoU$\uparrow$ & AE$\downarrow$ & LE$\downarrow$ \\
    \midrule
    PhysX-Anything~\cite{physxanything} & 19.7 & $-$0.458 & $-$0.459 & 38.8 & 0.123 \\
    Artic. AnyMesh~\cite{qiu2025anymesh} & 57.6 & 0.172 & 0.158 & 21.7 & 0.043 \\
    Particulate~\cite{li2025particulate}     & 65.5 & 0.332 & 0.305 & 20.9 & 0.040 \\
    Instruct-Partic.~\cite{li2026instructparticulate} & 83.4 & 0.583 & 0.542 & 13.9 & 0.018 \\
    Articraft~\cite{articraft}               & 67.0 & $-$0.091 & $-$0.097 & 7.7 & 0.042 \\
    \vonecite                                    & \underline{89.8} & \underline{0.631} & \underline{0.595} & \best{4.5} & \underline{0.010} \\
    \midrule
    \ours                     & \best{90.9} & \best{0.662} & \best{0.624} & \underline{5.0} & \best{0.009} \\
    \bottomrule
  \end{tabular*}
  \vspace{-16pt}
\end{minipage}
\end{table}

%% file: fig/fig_hsi.tex
\begin{figure*}[t]
  \centering
  \includegraphics[width=\linewidth]{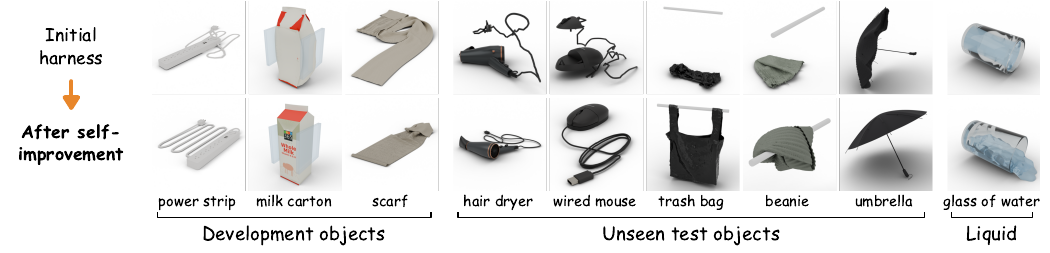}
  \vspace{-16pt}
  \caption{\textbf{Harness self-improvement.} Assets generated with the initial harness (top) and after the loop (bottom). The loop sees only the development objects and generalizes to the unseen test objects. The liquid is a separate experiment.}
  \label{fig:hsi}
  \vspace{-10pt}
\end{figure*}

%% file: tables/tab5_hsi.tex
\begin{table}[t]
  \centering\begin{minipage}{\narrowfloat\linewidth}
  \centering
  \caption{\textbf{Harness self-improvement} (\%). Cord Subset: the 19 test objects with a cord. SR: action success rate. The small numbers give its change against Initial (blue) and Final (brown).}
  \label{tab:hsi}
  \small
  \newcommand{\rise}[1]{\rlap{\raisebox{-0.4ex}{\hspace{0.5pt}\scalebox{0.66}{\textcolor[rgb]{0.10,0.35,0.75}{\textbf{$\boldsymbol{+}$#1}}}}}}
  \newcommand{\drop}[1]{\rlap{\raisebox{-0.4ex}{\hspace{0.5pt}\scalebox{0.66}{\textcolor[rgb]{0.60,0.33,0.08}{\textbf{$\boldsymbol{-}$#1}}}}}}
  \setlength{\tabcolsep}{0pt}
  \begin{tabular*}{\linewidth}{@{\extracolsep{\fill}}l cc cc cc@{\hspace{1.85em}}}
    \toprule
    & \multicolumn{2}{c}{Development} & \multicolumn{2}{c}{Cord Subset} & \multicolumn{2}{c@{\hspace{1.85em}}}{\bench} \\
    \cmidrule(lr){2-3} \cmidrule(lr){4-5} \cmidrule(lr{1.85em}){6-7}
    Harness & Stable & SR & Stable & SR & Stable & SR \\
    \midrule
    Initial & 87.5 & 77.0 & 34.2 & 45.6 & 71.7 & 64.4 \\
    Final   & \best{100} & \best{95.9} & \best{84.2} & \best{76.2} & \best{88.3} & \best{76.4}\rise{12.0} \\
    \midrule
    \multicolumn{7}{@{}l}{\textit{Final harness without the updates of one module}} \\
    w/o stability rules & 87.5 & 83.0 & 34.2 & 45.2 & 70.0 & 63.2\drop{13.2} \\
    w/o sim.-free validation & 95.8 & 91.2 & 63.2 & 65.1 & 88.3 & 75.1\drop{1.3} \\
    w/o in-sim.\ validation & 83.3 & 86.5 & 81.6 & 73.4 & 78.3 & 73.8\drop{2.6} \\
    \bottomrule
  \end{tabular*}
  \vspace{-8pt}
\end{minipage}
\end{table}

%% file: tables/tab2_ablation.tex
\begin{table}[t]
  \centering\begin{minipage}{\narrowfloat\linewidth}
  \centering
  \caption{\textbf{Cumulative ablation} on the 60 \bench test objects (\%). Each row adds one component. \textbf{Best} and \underline{second best}.}
  \label{tab:ablation}
  \small
  \setlength{\tabcolsep}{1pt}
  \begin{tabular*}{\linewidth}{@{\extracolsep{\fill}}cl ccc@{}}
    \toprule
    & Configuration & Stable & Comp.\ Acc. & Action SR \\
    \midrule
    A0 & \mini                          & 13.3 & \best{95.8} & 12.3 \\
    A1 & + Physics-Typed Parts         & 70.0 & 92.2 & 64.6 \\
    A2 & + Stability Rules               & \underline{90.0} & \underline{94.9} & \underline{81.8} \\
    A3 & + Simulation-Free Validation & \best{98.3} & \best{95.8} & \best{91.3} \\
    \bottomrule
  \end{tabular*}
  \vspace{-4pt}
\end{minipage}
\end{table}

%% file: tables/tab8_real.tex
\begin{table}[t]
  \centering\begin{minipage}{\narrowfloat\linewidth}
  \centering
  \caption{\textbf{Success of policies trained only on our assets} in simulation and on the real robot. Each task has 100 simulated demonstrations, and one policy per robot is trained on the 200 demonstrations of its two tasks and deployed without real-world data.}
  \label{tab:real}
  \small
  \setlength{\tabcolsep}{2pt}
  \begin{tabular*}{\linewidth}{@{\extracolsep{\fill}}l cccc@{}}
    \toprule
    & \multicolumn{2}{c}{Fold towel} & Rope to square & Hand over USB \\
    \cmidrule(lr){2-3}
    & UR7e & PiPER & UR7e & PiPER \\
    \midrule
    Sim (\%)  & 90 & 80 & 100 & 95 \\
    Real (\%) & 75 & 65 & 85 & 80 \\
    \bottomrule
  \end{tabular*}
\end{minipage}
\end{table}

%% file: fig/fig5_real.tex
\begin{figure}[t]
  \centering\begin{minipage}{\narrowfloat\linewidth}
  \centering
  \includegraphics[width=\linewidth]{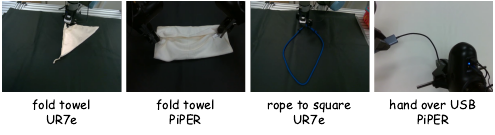}
  \caption{\textbf{Real-robot rollouts} of policies trained only on our assets, one frame for each setting of \cref{tab:real}.}
  \label{fig:real}
  \vspace{-10pt}
\end{minipage}
\end{figure}

%% file: sec/5_conclusion.tex
\section{Conclusion}
\label{sec:conclusion}

We presented \ours, self-improving physics-typed programmatic modeling of everyday objects, whose loop writes fixes into the harness system instead of repairing single assets.
It generates more stable and functional objects than prior generators, its improvements carry over to unseen objects, the same loop adds support for liquids, and policies trained on its assets transfer to a real robot.
\textbf{Limitations.} An asset that simulates correctly may still interact differently with a robot, since this also depends on the collision geometry and physical settings of the gripper, and we have not yet evaluated this effect systematically.

%% file: supp/0_guide.tex
\section*{Guide to the appendix}
The appendix provides additional method details, the benchmark and the dataset, experimental details, details of harness self-improvement, additional qualitative results, and prompts.
\begin{itemize}
    \item \Cref{sec:supp-impl}: the realization of each part type, the couplings for every pair of types, and the full lists of stability rules and validation checks.
    \item \Cref{sec:supp-dailyact}: the roles of the development set and the test set, the objects of both with their parts and actions, the action library with its criteria, and the categories of USDCraft-Daily-10K.
    \item \Cref{sec:supp-exp}: the setting of every method, the conversion of external assets to OpenUSD, the metrics and the vision-language judge, the scope of time and cost, and the setting of the real-robot experiment.
    \item \Cref{sec:supp-hsi}: the harness behind the main results, the protocol and the rounds of the self-improvement experiment, the updates kept by the loop, and the liquid experiment.
    \item \Cref{sec:supp-qual}: a gallery of objects of USDCraft-Daily-10K generated by \ours.
    \item \Cref{sec:supp-prompts}: the prompts of \mini and of the vision-language judge.
\end{itemize}

%% file: supp/1_implementation.tex
\section{Additional Method Details}
\label{sec:supp-impl}

\subsection{Realization of the part types}
\label{sec:supp-types}
\Cref{tab:supp-types} lists what the compiler emits for each part type and which quantities the agent states.
A liquid is not a part type.
It is declared as the content of a rigid container with a fill level, and the compiler samples it as a PhysX particle fluid in the cavity of the container.

\subsection{Couplings for every pair of types}
\label{sec:supp-couplings}
\Cref{tab:supp-couplings} completes the couplings of \cref{sec:method-typing} for all pairs of types.
A deformable part accepts only a fixed coupling, so joints with a degree of freedom exist only between rigid parts.
A rod connects to a shell or a volume through a rigid fitting, since both ends of a rod must be rigid parts.

\begin{table}[!htb]
  \centering\begin{minipage}{\narrowfloat\linewidth}
  \centering
  \caption{\textbf{Coupling per pair of part types.}}
  \label{tab:supp-couplings}
  \small
  \begin{tabular*}{\linewidth}{@{\extracolsep{\fill}}p{0.27\linewidth} p{0.66\linewidth}@{}}
    \toprule
    Pair & Construction emitted by the compiler \\
    \midrule
    Rigid--rigid & joint in the articulation tree \\
    Rigid--rod & end joint with stiffness $2EI/l$ \\
    Rod loop & closing joint outside the articulation tree with the stiffness of an end joint \\
    Rigid--shell, rigid--volume & nodes within 4\,mm of the rigid part are pinned and contacts between the two are filtered \\
    Shell--shell & seam nodes within 1\,mm are merged into shared nodes of one mesh \\
    Shell--volume, volume--volume & nodes are pinned only where the two meshes overlap \\
    Rod--shell, rod--volume & through a rigid fitting \\
    \bottomrule
  \end{tabular*}
\end{minipage}
\end{table}

\begin{table*}[t]
  \centering
  \caption{\textbf{Realization of the part types.} $EI$: bending stiffness, $\lambda$: mass per length, $r$: rod radius, $E$: Young's modulus, $\nu$: Poisson's ratio.}
  \label{tab:supp-types}
  \small
  \begin{tabular*}{\linewidth}{@{\extracolsep{\fill}}l p{0.22\linewidth} p{0.30\linewidth} p{0.22\linewidth}@{}}
    \toprule
    Type & PhysX realization & Discretization set by the compiler & Stated by the agent \\
    \midrule
    Rigid & articulation link with joints & colliders derived from the visual geometry by convex decomposition, or a signed distance field for parts that receive another part & mass, inertia, joint limits and friction \\
    Rod & chain of rigid capsules in the articulation, joined by joints with spring drives for bending and twist & segment length of half the gravity bending length $(EI/\lambda g)^{1/3}$, between $4r$ and $25r$, with 6 to 64 segments & centerline, $r$, $\lambda$, $EI$ \\
    Shell & FEM surface deformable with self-collision & the authored triangle mesh is simulated as is & mesh, thickness, density, $E$, $\nu$ \\
    Volume & FEM volume deformable & hexahedral grid with cells of at least 1.5\,mm, split into tetrahedra & closed mesh, mass, $E$ and $\nu$ or a material preset \\
    \bottomrule
  \end{tabular*}
\end{table*}

\begin{table*}[t]
  \centering
  \caption{\textbf{Stability rules.} Each rule sets a solver or discretization variable at compile time. $k$: joint stiffness, $l$: segment length, $M$: mass carried by a rod, $L_b$: gravity bending length of a shell, $L$: its largest extent, $\rho_A$: areal density.}
  \label{tab:supp-rules}
  \small
  \begin{tabular*}{\linewidth}{@{\extracolsep{\fill}}l p{0.17\linewidth} p{0.33\linewidth} p{0.30\linewidth}@{}}
    \toprule
    Type & Variable & Value & Purpose \\
    \midrule
    Rod & joint stiffness & $k = EI/l$ for bending and $GJ/l$ for twist, doubled at a fitting & a joint at a fitting represents half a segment \\
    Rod & joint armature & $a = 4k\,\Delta t^{2}$ & keeps the joint mode below the step rate \\
    Rod & joint damping & $0.2\,\mathrm{s} \cdot k$ & damps the chain \\
    Rod & armature and damping & $\times 5$ when $gMl^{2}/EI \ge 1$ and $\times 20$ when it is $\ge 1000$ & a light rod that carries a heavy end \\
    Shell & solver iterations & 128 if $L_b/L \ge 0.3$, otherwise 16 & a self-supporting wall is otherwise too soft \\
    Shell & rest shape & the authored shape is the rest shape & a drawn shell keeps its form \\
    Shell & linear damping & $1\,\mathrm{s^{-1}}$ for $\rho_A \le 0.25\,\mathrm{kg/m^2}$, falling to zero at 0.4 & stands in for air drag on light film \\
    Volume & solver iterations & 128 above 20 grid cells, otherwise 16 & a fine grid needs more iterations \\
    Volume & grid resolution & lowered until cells are at least 1.5\,mm & cells below this size are unstable \\
    Coupling & inertia of a pinned rigid part & raised to that of the pinned nodes at their lever arm & a light fitting on a soft body \\
    Rigid & joint armature & at least the inertia of the child subtree, up to $10^{-5}\,\mathrm{kg\,m^2}$ & light links on passive joints \\
    \bottomrule
  \end{tabular*}
\end{table*}

\begin{table*}[t]
  \centering
  \caption{\textbf{Validation checks on deformable parts.} $H_c$: unsupported standing height, $h$: collision rest offset, $e$: median edge length, E: error, W: warning.}
  \label{tab:supp-checks}
  \small
  \begin{tabular*}{\linewidth}{@{\extracolsep{\fill}}l p{0.33\linewidth} c p{0.38\linewidth}@{}}
    \toprule
    Type & Condition flagged & & What the agent is told to change \\
    \midrule
    Rod & armature below $10^{-6}$ of the inertia it swings, or $5\times10^{-6}$ for a closed rod & E & stiffen the rod or lighten what it carries \\
    Rod & centerline with a pitch below $2.5r$ or a turn above 0.35\,rad at a fitting & E & redraw the centerline \\
    Rod & effective modulus outside $10^{5}$ to $2.5\times10^{11}$\,Pa & W & check the units of $EI$ \\
    Shell & $H_c/L_b > 10$ with less than half of the height held & W & lay the cloth down or hold it \\
    Shell & $h/e$ below 0.3 for cloth or 0.2 for a shell & W & raise the rest offset or refine the mesh \\
    Shell & stacked layers with $h/e < 0.1$ & E & unfold the layers or refine the mesh \\
    Shell & wrinkles longer than $2.5\,L_b$ & W & such wrinkles sag flat \\
    Volume & mesh not closed or with inconsistent winding & E & close the mesh \\
    Volume & density outside 5 to 3000\,kg/m$^3$ & W & check the mass \\
    Coupling & attachment that pins no node & E & make the two parts overlap \\
    Coupling & fewer than 3 nodes pinned between two deformables & W & enlarge the contact \\
    Asset & center of mass more than 2\,mm outside its support & W & the asset tips over at rest \\
    \bottomrule
  \end{tabular*}
\end{table*}

\subsection{Stability rules and validation checks}
\label{sec:supp-rules}
\Cref{sec:method-rules,sec:method-validation} give one rule each for rods and shells and one validation check.
\Cref{tab:supp-rules} lists the rules of the released harness that set a solver or discretization variable, and \cref{tab:supp-checks} lists its validation checks on deformable parts.
All thresholds assume a time step of $1/120$\,s and were measured in Isaac Sim.
An error blocks completion, and a warning is returned to the agent, which judges it.

%% file: supp/2_dailyact.tex
\section{Benchmark and Dataset}
\label{sec:supp-dailyact}

\subsection{DailyAct and development set}
\label{sec:supp-devtest}
We use two disjoint sets of objects with different roles.
The development set has 24 objects and is the only data the self-improving loop sees.
\bench has 60 objects and is used only for evaluation.
No object appears in both sets, and the \bench objects, their photographs and their annotations were never given to the generating or the improving agent.
The harness behind the main results was built without access to the \bench objects.

Both sets are annotated by hand in the same format, namely the parts of the object, the physical type of each part, and its everyday actions with the expected responses.
The two sets also differ in the kinds of objects they contain.
We call two objects of the same object type if they are the same kind of everyday object, such as two plush toys or two sneakers.
Of the 60 test objects, 49 have no object of the same object type in the development set.
The other 11 share their object type with a development object but are different instances with their own photographs, namely the knitted hat, the shorts, the dishcloth, the bead bracelet, the canvas shoe, the two plush key rings and the four plush toys.
\Cref{tab:supp-typesplit} splits the result of the self-improvement experiment of \cref{sec:exp-hsi} by these two subsets.
The gain on objects of a new object type is as large as on objects of a type seen in development.

\begin{table}[t]
  \centering\begin{minipage}{\narrowfloat\linewidth}
  \centering
  \caption{\textbf{Test objects by type overlap with the development set.} Action SR (\%) of the self-improvement experiment, mean of two generations.}
  \label{tab:supp-typesplit}
  \small
  \begin{tabular*}{\linewidth}{@{\extracolsep{\fill}}l c c c@{}}
    \toprule
    Test objects & Objects & Initial & Final \\
    \midrule
    Type absent from development & 49 & 65.2 & 77.4 \\
    Type present in development & 11 & 61.3 & 72.6 \\
    \bottomrule
  \end{tabular*}
\end{minipage}
\end{table}

\begin{figure*}[t]
  \centering
  \includegraphics[width=\linewidth]{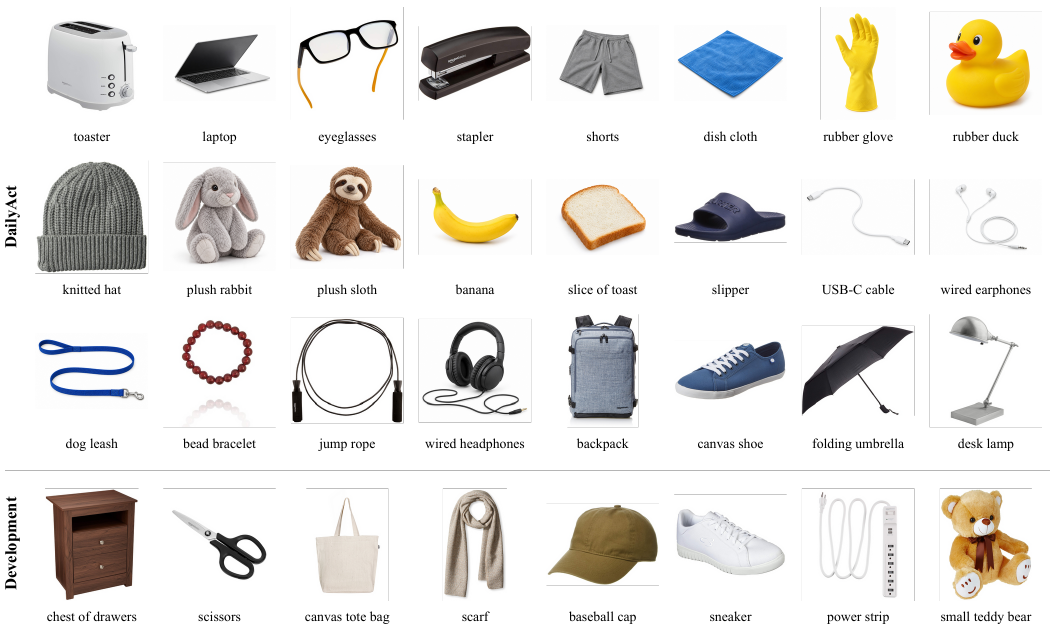}
  \caption{\textbf{Input photographs} of 24 of the 60 \bench objects and 8 of the 24 development objects.}
  \label{fig:supp-gallery}
\end{figure*}

\label{sec:supp-objects}
\Cref{fig:supp-gallery} shows the input photographs of 24 \bench objects and 8 development objects, and \cref{tab:supp-objects} lists every object of both sets with its annotated parts and actions.
\bench has 8 rigid articulated objects and 52 objects in the deformable group, of which 13 consist of shells or cloth, 12 are single solid bodies, 12 contain rods and 15 combine parts of different physical types.
Its 60 objects have 116 annotated parts, of which 55 are rigid, 19 rods, 24 shells and 18 volumes.
The objects come from kitchen, bathroom, clothing, desk, electronics, toy, cleaning and travel settings.
The \bench objects were fixed before any method was run on them.

\subsection{Actions and expected responses}
\label{sec:supp-actions}
\Cref{tab:supp-actions} lists the action library with the criterion that decides whether a response matches the expected one, and the number of annotated actions of each kind.
The thresholds are the same for every method, and an annotation may adjust one to the object, such as a smaller compression for a plush toy.
Every object is picked up, and the other actions are annotated per object.
In every action run, the connections between parts must also hold within 5\,mm, no point may sink more than 5\,mm into the table, no part may move faster than 2\,m/s for 0.1\,s or longer, and a volume part must end with at most 1\% of its tetrahedra inverted and its volume within 10\% of the rest volume.
\bench has 130 actions, 17 on rigid and 113 on deformable objects, and the development set has 59.
Each action of \bench runs three times as described in \cref{sec:bench}.

\begin{table}[!htb]
  \centering\begin{minipage}{\narrowfloat\linewidth}
  \centering
  \caption{\textbf{Action library} with the criterion for a matching response and the number of actions in \bench (Test) and in the development set (Dev).}
  \label{tab:supp-actions}
  \small
  \setlength{\tabcolsep}{3pt}
  \begin{tabular*}{\linewidth}{@{\extracolsep{\fill}}l p{0.60\linewidth} r r@{}}
    \toprule
    Action & Execution and criterion & Test & Dev \\
    \midrule
    Pick up & the grip lifts the named part by 10\,cm, the object rises by at least 80\% of the lift, and its mass is within a factor of two of the annotated mass & 60 & 24 \\
    Squeeze & the part is pressed by 30\% of its height from the sides or from above, a soft part gives way by at least 10\% and recovers at least 90\% of it, and a stiff part gives way by less than 2\% & 24 & 11 \\
    Open/close & the part moves on a joint by at least 70\% of the commanded travel while the base moves less than 3\,cm & 10 & 7 \\
    Pull & the pulled part follows at least 80\% of the pull & 9 & 3 \\
    Hang & the hung part ends within 3\,cm of the bar, and the bar does not pass through the object & 11 & 5 \\
    Put in & a block dropped into the object stays inside it, or the object placed on a plate rests on it & 4 & 6 \\
    Fold & the extent along the fold axis shrinks to at most 75\% & 9 & 3 \\
    Stretch & the part lengthens by at least 10\% while held and keeps at most 20\% of the gain after release & 3 & 0 \\
    \midrule
    Total & & 130 & 59 \\
    \bottomrule
  \end{tabular*}
\end{minipage}
\end{table}
\input{supp/tab_objects}

\subsection{USDCraft-Daily-10K}
\label{sec:supp-10k}
\begin{figure}[!htb]
  \centering\begin{minipage}{\narrowfloat\linewidth}
  \centering
  \includegraphics[width=0.5\linewidth]{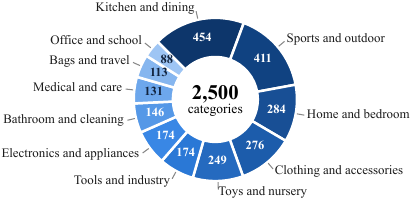}
  \caption{\textbf{USDCraft-Daily-10K categories} by setting of use.}
  \label{fig:supp-10k}
\end{minipage}
\end{figure}

USDCraft-Daily-10K contains 10,000 objects in 2,500 object categories, four per category.
The categories are organized by the setting in which the objects are used into 11 groups (\cref{fig:supp-10k}).
\Cref{tab:supp-10k} reports the categories and objects per group, the number of categories that contain each part type or a liquid, and example categories.

\begin{table*}[t]
  \centering
  \caption{\textbf{USDCraft-Daily-10K by setting of use.} Each category has four objects. The columns Rigid to Liquid count the categories that contain a part of that type or a liquid.}
  \label{tab:supp-10k}
  \small
  \setlength{\tabcolsep}{4pt}
  \begin{tabular*}{\linewidth}{@{\extracolsep{\fill}}l r r r r r r r l@{}}
    \toprule
    Setting & Categories & Objects & Rigid & Rod & Shell & Volume & Liquid & Example categories \\
    \midrule
    Kitchen and dining & 454 & 1,816 & 161 & 45 & 203 & 214 & 84 & donut, coffee mug, soup bowl \\
    Sports and outdoor & 411 & 1,644 & 250 & 128 & 228 & 167 & 10 & hammock, tennis net, swim cap \\
    Home and bedroom & 284 & 1,136 & 101 & 72 & 193 & 99 & 1 & bed sheet, quilt, throw blanket \\
    Clothing and accessories & 276 & 1,104 & 110 & 29 & 247 & 41 & 0 & T-shirt, sweater, jeans \\
    Toys and nursery & 249 & 996 & 112 & 25 & 94 & 181 & 2 & teddy bear, stress ball, play tunnel \\
    Tools and industry & 174 & 696 & 100 & 81 & 72 & 39 & 1 & bungee cord, tool bag, paint pail \\
    Electronics and appliances & 174 & 696 & 155 & 145 & 36 & 23 & 0 & USB cable, power cord, hair dryer \\
    Bathroom and cleaning & 146 & 584 & 75 & 31 & 82 & 49 & 3 & bath pouf, towel, angle broom \\
    Medical and care & 131 & 524 & 77 & 29 & 72 & 42 & 11 & arm sling, IV tubing, finger splint \\
    Bags and travel & 113 & 452 & 79 & 24 & 100 & 30 & 0 & tote bag, backpack, duffel bag \\
    Office and school & 88 & 352 & 35 & 14 & 69 & 16 & 0 & envelope, sketchbook, pencil case \\
    \midrule
    Total & 2,500 & 10,000 & 1,255 & 623 & 1,396 & 901 & 112 & \\
    \bottomrule
  \end{tabular*}
\end{table*}

%% file: supp/tab_objects.tex
\begin{table*}[t]
  \centering
  \caption{\textbf{Objects, annotated parts and actions} of \bench and of the development set. Parts: R rigid, Rod, Sh shell, Vol volume, with the number of parts if above one. Actions: SQ squeeze, OC open or close, PL pull, HG hang, PI put in, FD fold, ST stretch. Every object is also picked up, and a dash marks an object with no further action.}
  \label{tab:supp-objects}
  \scriptsize
  \setlength{\tabcolsep}{3pt}
  \begin{tabular*}{\linewidth}{@{\extracolsep{\fill}}l l l @{\hspace{14pt}} l l l@{}}
    \toprule
    Object & Parts & Actions & Object & Parts & Actions \\
    \midrule
    \multicolumn{6}{@{}l}{\textit{\bench (60 test objects)}} \\
    bifold wallet & 2R & OC & silicone baby teether & Vol & SQ \\
    electric kettle & 2R & OC & slice of bread & Vol & SQ, PI \\
    eyeglasses & 3R & OC & soft rubber dinosaur toy & R & SQ \\
    laptop & 2R & OC & USB-C cable & 2R, Rod & PL \\
    spring clothespin & 2R & OC & beaded bracelet & Rod & HG, ST \\
    stapler & 2R & OC & dog leash & R, Rod & HG \\
    storage box with hinged lid & 2R & OC, PI & extension spring & Rod & PL, ST \\
    toaster & 2R & OC & hair dryer with power cord & 2R, Rod & PL \\
    cotton shorts & Sh & FD & jump rope & 2R, Rod & -- \\
    knitted beanie & Sh & HG, FD & lanyard with badge holder & 2R, Rod & HG \\
    knitted glove & Sh & FD & laptop charger with cable & 2R, Rod & PL \\
    microfiber dish cloth & Sh & FD, HG & shoelace & Rod & PL \\
    open zipper storage bag & Sh & FD & water bottle with carry loop & 2R, Rod & -- \\
    oven mitt & Sh & SQ & wired computer mouse & 2R, Rod & -- \\
    pillowcase & Sh & FD & wired in-ear earphones & 2R, Rod & -- \\
    plastic trash bag & Sh & HG & backpack & R, 3Sh & HG \\
    rubber cleaning glove & Sh & -- & cheetah plush keychain & R, Rod, Vol & SQ, HG \\
    rubber duck & Sh & SQ & desk lamp with power cord & 4R, Rod & OC, PL \\
    sealed potato-chip bag & Sh & SQ & folding umbrella & 2R, Sh & OC \\
    silicone wristband & Sh & PL, ST & hand scrub brush & R, Vol & SQ \\
    sock & Sh & FD & hoodie with drawstring & Rod, Sh & FD, PL \\
    banana & Vol & SQ, PI & kitchen apron & Rod, Sh & HG, FD \\
    eraser & Vol & SQ & lace-up canvas sneaker & R, Rod, Sh & SQ, PL \\
    foam slide slipper & Vol & SQ & plush bunny keychain & R, Rod, Vol & SQ, HG \\
    foam stress ball & Vol & SQ & silicone spatula & R, Vol & SQ \\
    leopard-print plush bear & Vol & SQ & sports watch & 2R, Sh & HG \\
    mesh bath pouf & Vol & SQ & teddy bear with ribbon bow (60 cm) & Sh, Vol & SQ \\
    okra pod & Vol & SQ, PI & toothpaste tube & R, Sh & SQ \\
    plush bunny & Vol & SQ & wired over-ear headphones & 4R, Rod, 2Vol & SQ \\
    plush sloth & Vol & SQ & zippered first-aid pouch & R, Sh & SQ \\
    \midrule
    \multicolumn{6}{@{}l}{\textit{Development set (24 objects)}} \\
    USB hub with cable & 2R, Rod & PL, PI & microwave oven & 3R & OC \\
    baseball cap & R, Sh & SQ & milk carton & Sh & SQ \\
    beaded dinosaur keychain & 2R, Rod & HG & nightstand with two drawers & 3R & OC \\
    canvas tote bag & 2Sh & HG, PI & open cardboard box & 2R & OC, PI \\
    chocolate chip cookie & R & SQ, PI & power strip with cord & 2R, Rod & PL, HG \\
    chocolate croissant & Vol & SQ, PI & printed T-shirt & Sh & FD \\
    cinnamon roll & Vol & SQ, PI & pump bottle of hand sanitizer & R, Sh & OC, SQ \\
    ice tongs & 2R & OC & scissors & 2R & OC \\
    kitchen sponge & 2Vol & SQ & sneaker with laces & R, Rod, Sh & SQ, PL \\
    kitchen towel & Sh & HG, FD & teddy bear (33 cm) & Vol & SQ \\
    knitted scarf & Sh & FD, HG & toilet plunger & R, Vol & SQ \\
    mayonnaise squeeze bottle & R, Sh & SQ & trigger spray bottle & 2R, Sh & OC \\
    \bottomrule
  \end{tabular*}
\end{table*}

%% file: supp/3_experiments.tex
\section{Experimental Details}
\label{sec:supp-exp}

\subsection{Settings of the compared methods}
\label{sec:supp-settings}
\Cref{tab:supp-baselines} lists the limits of every method on \bench.
The methods that only call a language model have 1,920\,s per object, and DiagGen and PhysAg3D, which also run a 3D generator on the GPU, have three hours.
\mini is a single agent session that writes a script producing a PhysX asset with OpenUSD, NumPy and trimesh, without our SDK, rules or validation.
Its prompt, adapted from the Mini Workflow of \vone to a photograph as input, is given in \cref{sec:supp-mini-prompt}.
PhysAg3D is limited to two acceptance passes and two repairs per object.

\begin{table}[t]
  \centering\begin{minipage}{\narrowfloat\linewidth}
  \centering
  \caption{\textbf{Limits of every method on \bench.} Assets: objects for which the method produces an asset, out of 60.}
  \label{tab:supp-baselines}
  \small
  \begin{tabular*}{\linewidth}{@{\extracolsep{\fill}}l l l c@{}}
    \toprule
    Method & Time & Limit within a run & Assets \\
    \midrule
    Articraft & 1,920\,s & 100 turns & 58 \\
    \vone & 1,920\,s & 64 turns & 57 \\
    DiagGen & 3\,h & -- & 58 \\
    PhysAg3D & 3\,h & 2 passes, 2 repairs & 53 \\
    \mini & 1,920\,s & -- & 60 \\
    \ours & 1,920\,s & 64 turns & 60 \\
    \bottomrule
  \end{tabular*}
\end{minipage}
\end{table}

\subsection{Conversion of external assets to OpenUSD}
\label{sec:supp-conversion}
The conversion of the assets of DiagGen and PhysAg3D keeps every quantity that the method produced and sets only what has no counterpart in its output.

\paragraph{DiagGen.}
DiagGen outputs one tetrahedral mesh with a part label and material parameters per part.
Each part becomes one PhysX volume deformable built from the closed boundary surface of that part.
The Young's modulus, Poisson's ratio, density and friction of every part, the geometry, the part segmentation, the scale and the textured surface are carried over unchanged.
The simulation mesh is rebuilt by PhysX, and the solver iterations, collision offsets and damping take the same default values as in \ours.

\paragraph{PhysAg3D.}
PhysAg3D outputs a MuJoCo model with a textured mesh.
Bodies welded together become one rigid body each, with their masses, centers of mass, inertia and collision primitives.
Joints keep their axes, anchors, limits, stiffness and damping.
Deformable regions become PhysX surface or volume deformables with the material parameters of the model.
The demonstration rig of the model, namely its actuators and the bodies of its virtual hand, is removed, and a base that is welded to the world is released so that the object can be picked up.
Tendons that span several joints have no counterpart and are dropped.

\subsection{Metrics}
\label{sec:supp-metrics}
\paragraph{Stable.}
An object is stable if its asset loads, comes to rest and passes the stability conditions of \cref{sec:supp-actions} in every action run.
An asset is at rest once every rigid body and every deformable centroid stays within 1\,mm over one second.

\paragraph{Component accuracy.}
Component accuracy is the share of annotated parts whose physical type in the asset equals the annotated type.
The type of a part is read from the USD schemas of the asset, so the metric applies to the output of any method.
A thin-walled container such as a carton or a tube is annotated as a shell, and a volume is also accepted for it.

\paragraph{Vision-language judge.}
The judge is Claude Opus 5.5 with medium reasoning effort.
For Condition it receives the input photograph and five renderings of the asset from fixed views on the same workbench.
For Physics it receives the photograph, the typical size and mass of the object, a neutral description of one action that does not state the expected outcome, and 16 frames sampled evenly from the simulation video of that action.
Each asset is judged alone in a fresh request without the name of the method.
The two prompts are given in \cref{sec:supp-judge}.

\paragraph{Objects without an asset.}
\Cref{tab:supp-baselines} gives the number of objects with an asset per method.
Articraft reaches its turn limit on two objects.
\vone declines two objects and exceeds the time limit on one.
The 3D generator of DiagGen fails on two objects, and that of PhysAg3D runs out of memory on seven.

\subsection{Time and cost}
\label{sec:supp-cost}
Cost is the language-model usage of the run that produced the evaluated asset, priced at \$7 per million input tokens, \$0.70 per million cached input tokens and \$35 per million output tokens.
GPU time is not priced.
Time is the wall-clock time of generation, which for DiagGen and PhysAg3D includes their 3D generators.
Both are averaged over the objects with an asset.
\Cref{tab:supp-tokens} gives the token usage behind the cost.

\begin{table}[!htb]
  \centering\begin{minipage}{\narrowfloat\linewidth}
  \centering
  \caption{\textbf{Mean token usage per object} on \bench. Input includes cached tokens.}
  \label{tab:supp-tokens}
  \small
  \begin{tabular*}{\linewidth}{@{\extracolsep{\fill}}l r r r@{}}
    \toprule
    Method & Input (M) & Output (k) & Cost (\$) \\
    \midrule
    Articraft & 1.52 & 5.3 & 1.51 \\
    \vone & 0.46 & 4.3 & 0.71 \\
    DiagGen & 3.26 & 19.4 & 4.07 \\
    PhysAg3D & 10.24 & 55.2 & 9.73 \\
    \mini & 0.28 & 10.3 & 0.75 \\
    \ours & 0.52 & 5.0 & 0.92 \\
    \bottomrule
  \end{tabular*}
\end{minipage}
\end{table}

\subsection{Real-to-sim-to-real experiment}
\label{sec:supp-real}
\paragraph{Object reconstruction and scenes.}
Each object is reconstructed from one photograph of the real object, taken by the calibrated third-person camera of the robot cell.
SAM 3D~\cite{sam3d2025} first reconstructs an initial mesh of the object from this photograph.
\ours then runs in its reconstruction mode, in which the agent receives the initial mesh together with the photograph and writes the part program of the final asset.
No asset is edited by hand.
The towel is one shell, the rope is a rod with a rigid end and a rigid tie, and the USB cable is a rod between a rigid hub and a rigid plug.
The asset is placed in a simulated copy of the cell with calibrated cameras and is scaled uniformly by at most 7\% to fit the photograph.
The UR7e cell has one arm with a Robotiq 2F-85 gripper, one fixed camera and two wrist cameras.
The PiPER cell has two arms, one head camera and two wrist cameras.
The scenes run in Isaac Sim with PhysX at a time step of $1/120$\,s and are controlled at 15\,Hz.

\paragraph{Data collection.}
The demonstrations are produced without teleoperation.
For each task, a scripted program composes skills such as pinching, folding, moving and releasing, and the motions are planned with cuMotion.
The position and the heading of the object and the start joints of the robot are sampled for every episode, for example within 5\,cm and $30^{\circ}$ for the towel and within 3\,cm and $10^{\circ}$ for the rope.
An episode is kept only if it passes the success criterion of the task below.
For the two PiPER tasks, 128 of 140 and 108 of 147 episodes pass.
The recorded states of the kept episodes are then replayed and rendered with random lighting, sky, table material, up to three distractor objects and camera poses perturbed by up to 1\,cm and $2^{\circ}$.
The first 100 rendered episodes of each task form its training set.
Each step stores three images of $224\times224$ pixels, the joint state and the pose of the end effector, and the action is the joint target.

\paragraph{Success in simulation.}
Success is computed automatically from the simulation state.
The towel is folded if the folded half lies on the other half within 4\,cm and the footprint of the towel is at most 0.7 of its flat footprint.
The rope task succeeds if the rope lies flat on the table in the shape of a square with its two ends meeting.
The hand-over succeeds if one hand holds the hub at least 8\,cm above the table and the other hand holds the plug at least 5\,cm above it.
For the towel and the rope, the grippers must also be open at the end.
The Sim row of \cref{tab:real} evaluates each policy on 20 episodes with sampled object poses.

\paragraph{Policy and real trials.}
$\pi_{0.5}$ is fine-tuned from its base checkpoint for 20,000 steps with a batch size of 64 and predicts chunks of 30 actions at 15\,Hz.
One policy is trained for each robot on the 200 demonstrations of its two tasks.
On the real robot a trial is judged by a person with the same criterion as in simulation, and the object is placed anew for each of the 20 trials.

%% file: supp/5_selfimprove.tex
\section{Harness Self-Improvement}
\label{sec:supp-hsi}

\subsection{Harness of the main results}
\label{sec:supp-harness}
All results of \ours outside the self-improvement experiment use one fixed harness, which was built before that experiment.
It accumulates many rounds of the loop on a set of development objects that is larger than the 24 objects of the experiment, with Claude Opus 5.5 as the improving agent.
The objects of \bench were not used in any of these rounds.

\subsection{Details of the self-improvement experiment}
\label{sec:supp-hsi-protocol}
\paragraph{Initial harness and protocol.}
The self-improvement experiment repeats the loop once from a known start, so that its effect can be measured.
Its initial harness is derived from the fixed harness by removing the stability rules and the physical checks.
It keeps the part types, the couplings and the SDK, and the examples of the SDK keep their parameter values.
The improving agent is Claude Opus 5.5 with medium reasoning effort, and it runs the four rounds by itself.
The run was interrupted once and was resumed with a fixed message that asks the agent to continue from its files.
In each round the development objects are generated again with the current harness.
A change of in-simulation validation applies to the scoring of all rounds, so every number is scored with its final version.
The test objects are generated only with the initial and the final harness, twice each.
The two generations give 63.3\% and 65.4\% action success with the initial harness, and 76.7\% and 76.2\% with the final one.
In four rounds the loop recovers part of the fixed harness, which reaches 98.3\% stable objects and 91.3\% action success on \bench against 88.3\% and 76.4\% for the final harness of the experiment.
For the rows of \cref{tab:hsi} that remove the updates of one module, the seven rule updates are reverted and the same programs are compiled again, the four updates of simulation-free validation are reverted and the objects are generated again, and the same assets are scored with the initial in-simulation validation.
\Cref{tab:supp-rounds} lists the development results and the cost of each round.
The cost of a round covers the generation of the development objects and the improving agent.

\begin{table}[!htb]
  \centering\begin{minipage}{\narrowfloat\linewidth}
  \centering
  \caption{\textbf{Rounds of the self-improving loop} on the 24 development objects (\%).}
  \label{tab:supp-rounds}
  \small
  \begin{tabular*}{\linewidth}{@{\extracolsep{\fill}}l c c c c@{}}
    \toprule
    Harness & Stable & Action SR & Updates kept & Cost (\$) \\
    \midrule
    Initial & 87.5 & 77.0 & -- & -- \\
    Round 1 & 91.7 & 87.7 & 9 & 50 \\
    Round 2 & 95.8 & 94.8 & 4 & 33 \\
    Round 3 & 100 & 95.4 & 5 & 36 \\
    Round 4 & 100 & 95.9 & 2 & 28 \\
    \midrule
    Total & & & 20 & 147 \\
    \bottomrule
  \end{tabular*}
\end{minipage}
\end{table}

\paragraph{Updates kept by the loop.}
The agent proposes 24 updates and keeps 20, listed in \cref{tab:supp-updates}.
Seven are stability rules, four change simulation-free validation or the guidance returned to the generating agent, and nine correct in-simulation validation.
Of the four updates that are not kept, one causes a regression on a passing object, one is a static check whose prediction disagrees with simulation, and two are withdrawn by the agent before verification.

\begin{table*}[t]
  \centering
  \caption{\textbf{Updates kept by the self-improving loop.} Rule: stability rule. Sim-free: simulation-free validation and guidance. In-sim: in-simulation validation.}
  \label{tab:supp-updates}
  \footnotesize
  \begin{tabular*}{\linewidth}{@{\extracolsep{\fill}}c l l p{0.35\linewidth} p{0.34\linewidth}@{}}
    \toprule
    Round & Module & Part or action & Update & Failure it came from \\
    \midrule
    1 & Rule & rod & end-joint stiffness $2EI/l$, armature $4k\Delta t^2$, segment length from the gravity bending length & a cord diverges when pulled, hung or picked up \\
    1 & Rule & shell & the authored shape is the rest shape & the creases of a carton unfold at load \\
    1 & Rule & shell & solver iterations grow with the mesh resolution, from 16 to 128 & a hung bag stretches and slides off the bar \\
    1 & Rule & volume & softer material preset for stuffed bodies & a plush toy does not give way when squeezed \\
    1 & Sim-free & shell & guidance to author a flat textile as one flat sheet & a scarf built in the pose of its photograph cannot be folded \\
    1 & In-sim & all & a simulator process that hangs at start-up is restarted & a run left without a result \\
    1 & In-sim & all & a simulator process that crashes without a report is run once more & a run scored as failed without physics \\
    1 & In-sim & all & an action on a part that the asset lacks fails alone & one missing part aborted every action of the object \\
    1 & In-sim & fold, hang & grips and folds are planned in the frame of the turned asset & a turned towel is gripped by a corner \\
    2 & Rule & rigid & contacts are filtered between rigid parts fixed to the two sides of a joint & a blade jams on the part fixed to its partner \\
    2 & Sim-free & rigid & mass guidance for thin walls, with a check of the total mass & thin-walled containers several times too heavy \\
    2 & In-sim & open/close & the joint path is replanned from a shifted grip & a shifted grip on a short lever stops short \\
    2 & In-sim & pull & a slack cord is first drawn straight & a short pull never reaches the end of a slack cord \\
    3 & Rule & rigid & a mesh that receives one hull is exported as a convex hull & an object of several thousand beads never finishes loading \\
    3 & Sim-free & all & faster check for disconnected geometry & compilation of an object with many small parts times out \\
    3 & Sim-free & rod & guidance to build cord ends that a hand pulls as rods & laces drawn only in the texture cannot be pulled \\
    3 & In-sim & hang & a flat part that does not drape is stood on the bar & a key ring is laid along the bar \\
    3 & In-sim & hang & the bar is a solid cylinder & thin cord segments pass into a hollow bar \\
    4 & Rule & coupling & the margin that pins a rigid part in a volume grows with the cell size of the volume & a small fitting in a coarse volume comes loose \\
    4 & In-sim & hang & the gap to the bar is measured over all links of a cord & a cord resting on the bar is scored as fallen \\
    \bottomrule
  \end{tabular*}
\end{table*}

\paragraph{Liquid experiment.}
\Cref{tab:supp-liquid} lists the prompts of the liquid experiment and \cref{tab:supp-liquid-rounds} its rounds.
Each prompt is generated twice.
A case passes if the liquid stays in its container at rest and when carried, and leaves it when poured.
In the first round the agent documents the liquid declaration for the generating agent and adds an example, so that the liquid is no longer drawn as a visual.
In the second it enlarges the contact offset of the fluid particles, after deep columns of water leak through the seams of the container colliders, and adds guidance on the fill level and the capacity of the cavity.
The three held-out failures are a jug whose cavity is too large and an ice cube tray built as separate wells.

\begin{table}[!htb]
  \centering\begin{minipage}{\narrowfloat\linewidth}
  \centering
  \caption{\textbf{Prompts of the liquid experiment.}}
  \label{tab:supp-liquid}
  \footnotesize
  \begin{tabular*}{\linewidth}{@{\extracolsep{\fill}}p{0.97\linewidth}@{}}
    \toprule
    \textit{Development} \\
    A clear drinking glass filled with water, about 250 ml. \\
    A ceramic coffee mug with a handle, filled with hot coffee. \\
    A stemmed wine glass half full of red wine. \\
    A ceramic soup bowl full of soup. \\
    A clear plastic measuring cup with a handle and a pour spout, holding 300 ml of water. \\
    An open plastic PET water bottle with its cap off, three quarters full of water. \\
    An electric kettle with a hinged lid, filled with water. \\
    A glass laboratory beaker holding 200 ml of water. \\
    \midrule
    \textit{Held out} \\
    A flat-bottomed glass tumbler of orange juice. \\
    A porcelain teacup of tea on its saucer. \\
    A stainless steel dog bowl filled with water. \\
    A glass milk jug with a handle, half full of milk. \\
    A silicone ice cube tray with every compartment filled with water. \\
    A small round glass fishbowl two thirds full of water, no fish. \\
    \bottomrule
  \end{tabular*}
\end{minipage}
\end{table}

\begin{table}[!htb]
  \centering\begin{minipage}{\narrowfloat\linewidth}
  \centering
  \caption{\textbf{Rounds of the liquid experiment.} Passed cases over generated cases.}
  \label{tab:supp-liquid-rounds}
  \small
  \begin{tabular*}{\linewidth}{@{\extracolsep{\fill}}l l c@{}}
    \toprule
    Harness & Prompts & Passed \\
    \midrule
    Initial & development & 0 / 8 \\
    Round 1 & development & 7 / 16 \\
    Round 3 & development & 16 / 16 \\
    Round 3 & held out & 9 / 12 \\
    \bottomrule
  \end{tabular*}
\end{minipage}
\end{table}

%% file: supp/7_qualitative.tex
\section{Additional Qualitative Results}
\label{sec:supp-qual}
\begin{figure*}[p]
  \centering
  \includegraphics[width=\linewidth]{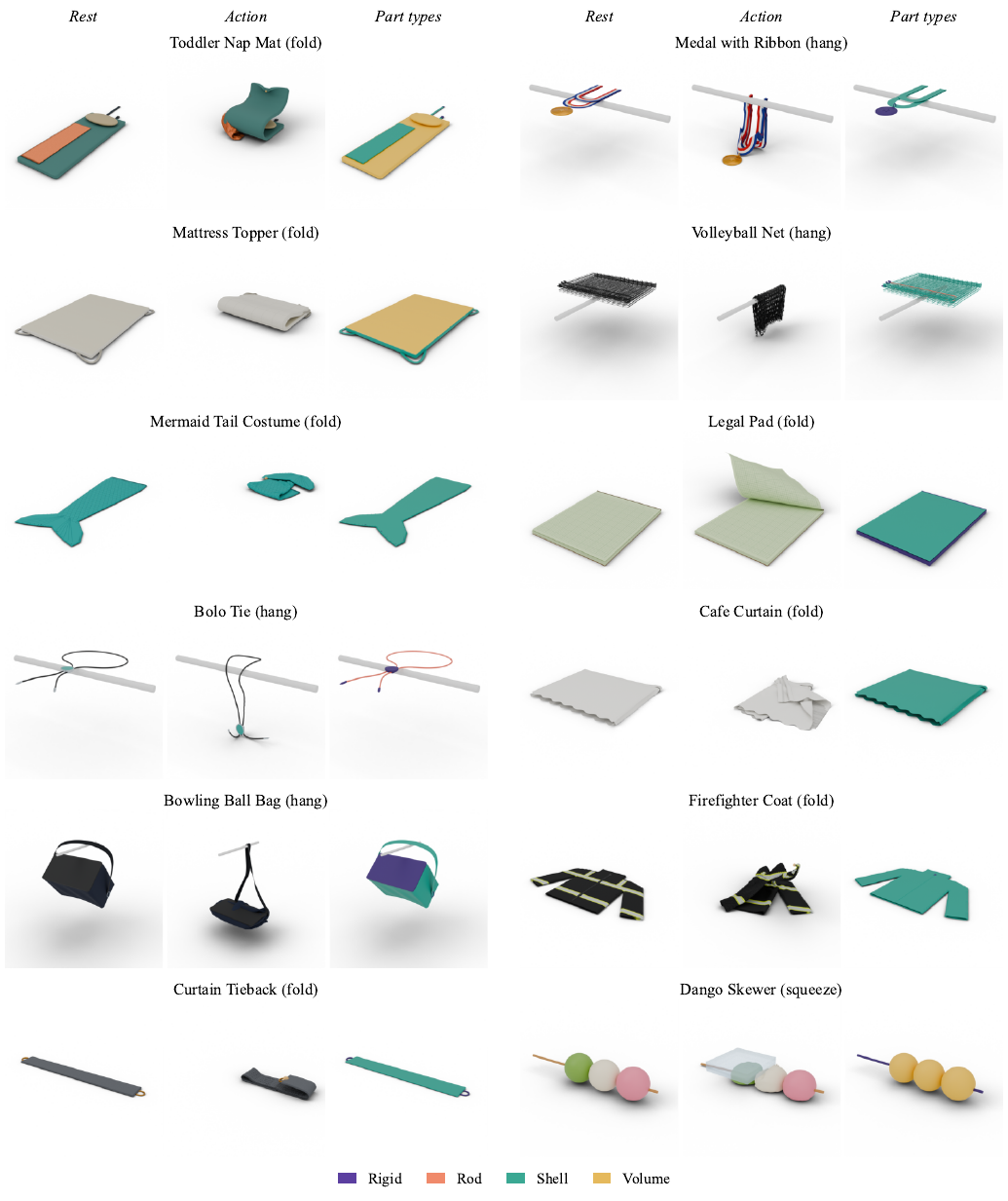}
  \caption{\textbf{Objects of USDCraft-Daily-10K generated by \ours.} Each object at rest, under the action named in brackets and with parts colored by physical type.}
  \label{fig:supp-results-a}
\end{figure*}

\begin{figure*}[p]
  \centering
  \includegraphics[width=\linewidth]{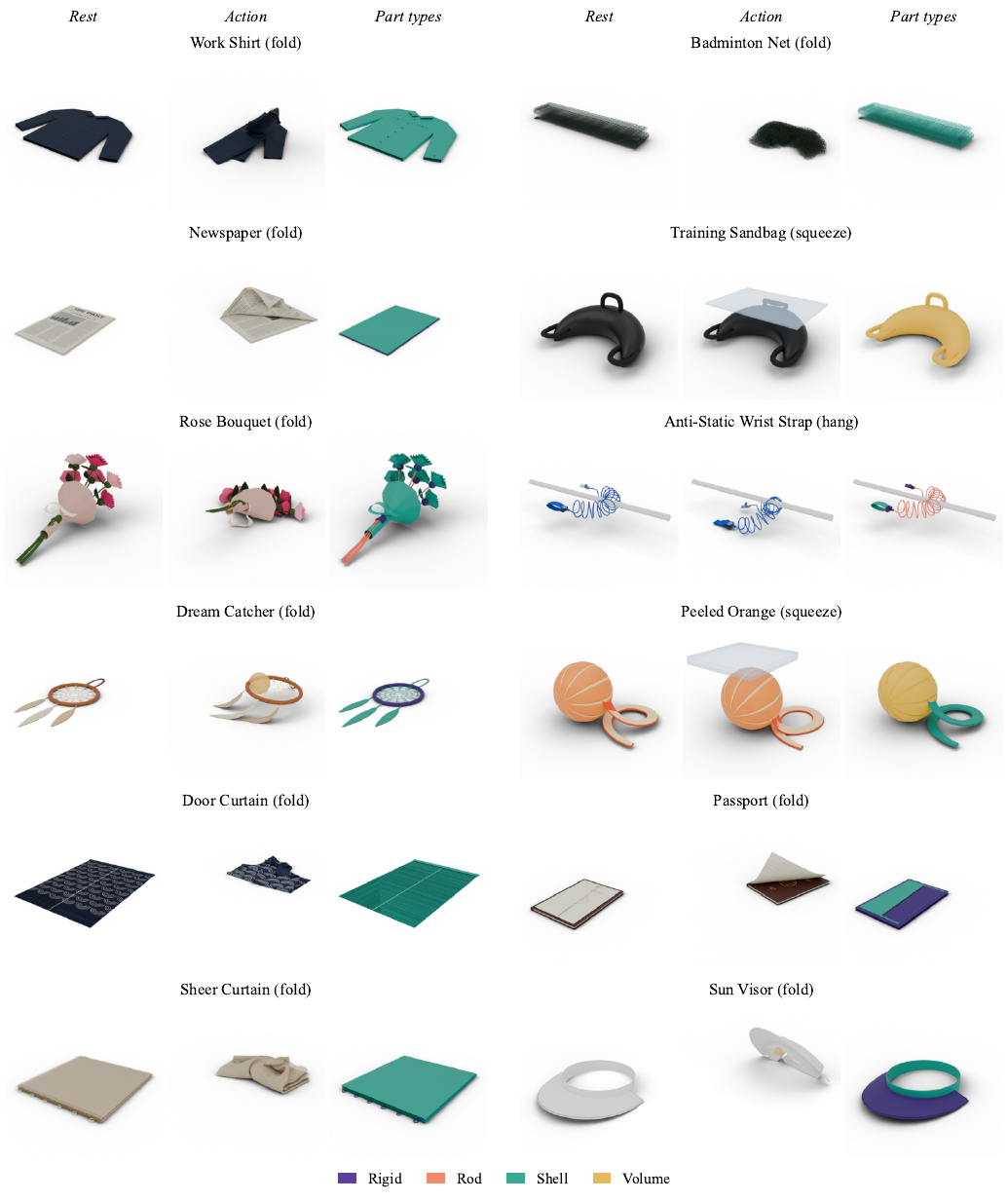}
  \caption{\textbf{Objects of USDCraft-Daily-10K generated by \ours}, continued.}
  \label{fig:supp-results-b}
\end{figure*}

\Cref{fig:supp-results-a,fig:supp-results-b} show 24 objects of USDCraft-Daily-10K generated by \ours, each at rest, under one action and with its parts colored by physical type.
The actions are folding, hanging on a bar and squeezing.

%% file: supp/9_prompts.tex
\clearpage
\section{Prompts}
\label{sec:supp-prompts}
The prompt of \mini and the Physics prompt of the vision-language judge are reproduced verbatim, and the Condition prompt is condensed to the dimension that we report.

\subsection{Mini Workflow prompt}
\label{sec:supp-mini-prompt}
The following prompt is given to \mini together with the photograph.
\begin{lstlisting}[style=paperprompt,basicstyle=\fontsize{6.5}{7.8}\selectfont\ttfamily,aboveskip=3pt,belowskip=3pt,breakatwhitespace=false]
Create the primary subject object shown in the attached input_image.jpg in the current directory. Deliver a reusable robotic-manipulation asset with a PhysX USD entrypoint, generated from one executable modeling definition.

Use the image to interpret identity, appearance, pose, required visible parts, functional structure and materials, including parts hidden in this view. Estimate realistic real-world dimensions from the image and the object category, and state the scale assumption briefly in validation.json. Build all final visual and collision geometry as a compact, editable procedural model in build_asset.py, using fitted analytic profiles and newly authored topology. Keep the object's distinctive shape, useful handles, cavities, openings and interior clearances. Check your candidate visually where rendering is available and repair observed defects.

Use only this image as object evidence. Work independently in this directory using available local tools, without accessing other cases, reference assets, repository code or previous results. Python provides OpenUSD (pxr), NumPy, trimesh and Pillow; use Blender if available. Scripts and intermediate renders may remain here. Put all final USD dependencies inside output/ using relative paths.

Physical requirements:
- Use meters, kilograms and Z-up; author explicit metersPerUnit=1, upAxis=Z and a valid default prim. Create a floating standalone asset, without a world-fixed root, ground plane or PhysicsScene. Configure any articulation consistently with its body/joint tree.
- Give each primary rigid body deliberate positive mass and collision geometry preserving openings and manipulation clearances. Provide consistent center of mass/inertia, or deliberately use collider-derived inertia/COM and record that choice. Every collider must resolve a physics material with explicit contact friction satisfying static >= dynamic >= 0 and nonnegative restitution. Contact friction is distinct from joint resistance; absolute static/dynamic joint-friction efforts must also satisfy static >= dynamic >= 0.
- Use the fewest physical degrees of freedom preserving ordinary use. Doors, lids, drawers and other moving pieces are separate rigid bodies with correct joints, anchors, axes and applicable limits; rigid objects need no invented joints. For every scalar joint, explicitly choose dry resistance, viscous damping, drive/passive behavior, and physical effort/velocity bounds or justified unbounded/not-applicable values. Zero resistance/damping is valid when deliberate. Ordinary passive interaction must not use target-position drives that automatically perform the interaction; a zero-stiffness damping drive is permitted for passive damping on PhysX.
- For a door/lid/slider expected to hold position under gravity, estimate the moving mass and center-of-mass lever arm or axial load, then select an actual hold mechanism with sufficient capacity in the relevant poses. Document the load estimate and hold capacity briefly per applicable joint. Free-fall, contact-supported or unsupported-hold mechanisms must be explicitly identified. Damping alone cannot provide static gravity hold. Do not apply a single unexplained friction value to all joints.
- Soft and flexible parts (fabric, bags, paper and cardboard sheets, cords and cables, chains, rubber, silicone, foam, dough, bread, plush) must deform in ordinary use as the real object does; do not leave them as rigid bodies or visual-only geometry. Use a surface deformable for thin sheets, a volume deformable for solid soft bodies, and for cords, cables and chains either a chain of small rigid bodies joined by joints or a deformable. Join each soft part to the part it is fixed to in the real object. Choose deliberate mass, stiffness, damping and friction for every soft part from its material.

Compact USD mapping reference (Isaac Sim 6 / PhysX 5; use raw typed attributes/API tokens if optional schema Python modules are absent):
* Common: UsdPhysics.RigidBodyAPI, MassAPI and CollisionAPI; UsdPhysics.MaterialAPI on UsdShade.Material, bound with materialPurpose="physics". Scalar joints use UsdPhysics.RevoluteJoint or PrismaticJoint; UsdPhysics.FixedJoint welds bodies. USD angular limits/velocities use degrees; scalar effort is N*m for hinges, N for sliders. Mesh colliders take UsdPhysics.MeshCollisionAPI approximation tokens such as convexHull, convexDecomposition or sdf (PhysxSDFMeshCollisionAPI).
* PhysX absolute resistance: apply API token PhysxJointAxisAPI:angular (or :linear); Float attributes physxJointAxis:angular:staticFrictionEffort, :dynamicFrictionEffort, :viscousFrictionCoefficient, :maxJointVelocity (replace angular with linear for sliders). Convert angular viscous coefficient from N*m*s/rad to N*m*s/degree by multiplying pi/180. Alternative load-proportional resistance uses PhysxJointAPI plus Float physxJoint:jointFriction; that dimensionless coefficient is not a hold torque. Passive UsdPhysics.DriveAPI:angular/linear may use stiffness=0, targetVelocity=0 and explicit damping; convert angular damping from per-radian to per-degree. Avoid double-counting viscous resistance.
* PhysX deformable body: apply OmniPhysicsDeformableBodyAPI on the soft part's Xform with Float omniphysics:mass. Its physics material (UsdShade.Material, materialPurpose="physics", bound to the body and its simulation/collision meshes) applies OmniPhysicsBaseMaterialAPI, OmniPhysicsDeformableMaterialAPI and PhysxDeformableMaterialAPI: Float omniphysics:density, :youngsModulus, :poissonsRatio, :staticFriction, :dynamicFriction and physxDeformableMaterial:elasticityDamping. PhysxBaseDeformableBodyAPI (or the surface/volume variant) adds Int physxDeformableBody:solverPositionIterationCount and Bool physxDeformableBody:selfCollision. Collision meshes take UsdPhysics.CollisionAPI and PhysxCollisionAPI Float physxCollision:restOffset/contactOffset.
* Surface deformable: a triangle UsdGeom.Mesh under the body with OmniPhysicsSurfaceDeformableSimAPI, Point3f[] omniphysics:restShapePoints, Int3[] omniphysics:restTriVtxIndices and Token omniphysics:restBendAnglesDefault (flatDefault or restShapeDefault), plus UsdPhysics.CollisionAPI. The body adds PhysxSurfaceDeformableBodyAPI; the material adds OmniPhysicsSurfaceDeformableMaterialAPI and PhysxSurfaceDeformableMaterialAPI: Float omniphysics:surfaceThickness, :surfaceBendStiffness and physxDeformableMaterial:bendDamping.
* Volume deformable: either author UsdGeom.TetMesh prims yourself (simulation mesh with OmniPhysicsVolumeDeformableSimAPI, collision mesh with UsdPhysics.CollisionAPI), or let PhysX cook them at load: apply PhysxAutoDeformableBodyAPI (optionally PhysxAutoDeformableHexahedralMeshAPI with UInt physxDeformableBody:resolution) on the body, target a closed triangle render Mesh with relationship physxDeformableBody:cookingSourceMesh and add empty child TetMesh prims for the simulation and collision meshes. Render, simulation and collision meshes each take OmniPhysicsDeformablePoseAPI:default with Token[] deformablePose:default:omniphysics:purposes = ["bindPose"] (and Point3f[] deformablePose:default:omniphysics:points for the render mesh).
* Deformable attachment: a Scope prim with PhysxAutoDeformableAttachmentAPI, relationships physxAutoDeformableAttachment:attachable0 (the deformable) and :attachable1 (a rigid body or another deformable), Bool physxAutoDeformableAttachment:enableDeformableVertexAttachments, :enableRigidSurfaceAttachments, :enableCollisionFiltering and Float physxAutoDeformableAttachment:deformableVertexOverlapOffset (metres).

Deliver build_asset.py plus output/physx.usd and output/validation.json. Running the build script must regenerate the entry from the same definition and declared local inputs. Verify the entry opens independently, has the declared frame/default prim and complete local dependency closure; inspect authored body, material, joint and deformable fields. Keep validation.json concise: scale and inertia choices, static check results, per-joint resistance/damping/drive choices and gravity-hold applicability with estimates, per-soft-part representation and material choices, and runtime status. Record runtime as "not_tested" unless an actual engine test ran; static USD checks do not prove simulation stability or motion correctness. Fix discovered errors. Final response: only the two output paths and build_asset.py, or FAILED if required outputs cannot be produced.
\end{lstlisting}

\subsection{Judge rubric}
\label{sec:supp-judge}
The first prompt is used for Condition and the second for Physics.
\begin{lstlisting}[style=paperprompt,basicstyle=\fontsize{7}{8.4}\selectfont\ttfamily]
You are judging one 3D asset that a method generated from a single reference photo. You see the reference photo, then five renders of the asset as authored (front, right, back, left, elevated three-quarter), all on the same grey workbench with the same lighting.

Condition - fidelity to the reference photo: is this the same object as the one in the photo? Judge the object's identity, overall shape and proportions, its parts and how they are arranged, colours, materials and distinctive features. Ignore the photo's background, other objects in the photo, lighting, the camera viewpoint and the workbench. A part of the object hidden in the photo may be completed in any reasonable way.

Judge only how the asset looks; its physical behaviour is judged separately.

Scores are integers 1-5:
1 = severe failure: this dimension fails fundamentally.
2 = major problems: the intent is recognisable but major requirements fail.
3 = basically acceptable, with conspicuous defects.
4 = well done, only minor local problems.
5 = complete and convincing: no obvious defect in the evidence shown.

Reply with JSON only:
{"condition": {"score": <1-5>, "reason": "<one or two sentences>"}}
\end{lstlisting}
\begin{lstlisting}[style=paperprompt,basicstyle=\fontsize{7}{8.4}\selectfont\ttfamily]
You are judging the physical behaviour of one simulated 3D asset of an everyday object. You see a reference photo of the real object, its typical size and mass, what the manipulation does, then 16 frames sampled evenly from the simulation video, in time order, each labelled with its time. A still image cannot show motion directly: compare consecutive frames carefully.

How to read the video: the robot gripper itself is not drawn. A small red sphere marks where the gripper holds the object; translucent slabs are pressing plates; a grey cylinder is a bar to hang things on; everything stands on a grey workbench. Do not penalise the missing hand.

Physical plausibility: does the object respond to this manipulation the way a real object of this kind would? Check, frame against frame:
- rigid parts stay rigid; soft parts bend, squash or drape with a stiffness believable for their material, neither stiff as wire nor limp as a cooked noodle where the real one is not;
- cords, straps and cloth keep their length (they do not stretch like rubber unless the real object is elastic) and hang or fold under gravity;
- parts connected to the held part move consistently with the connection: a free end pulled through a taut cord follows, an end resting on the table stays only if the cord is slack;
- joints move about sensible axes and parts stay attached;
- the bar and the plates never pass through the object: look closely where the object meets the bar or a plate (a thin bar may vanish into the object, or the object may hang impaled on the bar with no loop or opening around it); an object held up by a bar running through its material is implausible;
- nothing explodes, jitters, teleports, sinks into the table or passes through itself, and the object settles believably; where it comes to rest, it is balanced under gravity (an object hanging still with its bulk off to one side of its support is not).

Real objects of one kind vary (a charging cable may be stiff or floppy; a plush toy firm or soft), and there is no reference video of this exact object. Behaviour within the range of real objects of this kind should not score below 3, even if it is at the stiff or soft end of that range. This allowance covers stiffness only. Reserve 1-2 for behaviour that no real object of this kind would show, such as passing through the bar, a plate or the table, hanging off balance, fabric straps or cords staying rigid as rods under load, stretching, parts coming apart, or exploding.

Judge only the motion and deformation, not how closely the asset matches the photo or how good its textures look; those are judged separately.

Scores are integers 1-5:
1 = severe failure: this dimension fails fundamentally.
2 = major problems: the intent is recognisable but major requirements fail.
3 = basically acceptable, with conspicuous defects.
4 = well done, only minor local problems.
5 = complete and convincing: no obvious defect in the evidence shown.

First write what you observe happening across the frames, then score. Reply with JSON only:
{"observations": "<two to four sentences>",
 "physical": {"score": <1-5>, "reason": "<one or two sentences>"}}
\end{lstlisting}